\documentclass[10pt,twocolumn,letterpaper]{article}

\usepackage[pagenumbers]{cvpr} 

\usepackage[OT1]{fontenc}
\usepackage{tabularx}
\usepackage{multicol}
\usepackage{multirow}

\definecolor{cvprblue}{rgb}{0.21,0.49,0.74}
\usepackage[breaklinks,colorlinks,allcolors=cvprblue]{hyperref}

\def\confName{CVPR}
\def\confYear{2027}

\title{Benchmarking Zero-Shot RGB-Thermal Visual Grounding with\\Multimodal Large Language Models}

\author{%
	Yanfeng Liu\textsuperscript{1,2,3}\quad
	Xingyu Chen\textsuperscript{2}\quad
	Pinhan Fu\textsuperscript{1,3}\quad
	Yanlun Peng\textsuperscript{3}\quad
	Xianda Guo\textsuperscript{1,\ensuremath{\dagger}}\\[2pt]
	\textsuperscript{1}School of Computer Science, Wuhan University, Wuhan, China\\[2pt]
	\textsuperscript{2}Zhongguancun Academy, Beijing, China \ \ 
	\textsuperscript{3}Great Wall Motor, Beijing, China\\[2pt]
	{\small \textsuperscript{\ensuremath{\dagger}}Corresponding author.}\\[2pt]
	{\small \texttt{liuyanfeng99@whu.edu.cn, xianda\_guo@163.com}}\\[6pt]
	\url{https://github.com/lyf0801/RGBT-ZeroShot-Bench}
}
\makeatletter

\g@addto@macro\@maketitle{%
	\begin{minipage}{\textwidth}
		\vspace{-0.5cm}
		\centering
		\includegraphics[width=\linewidth]{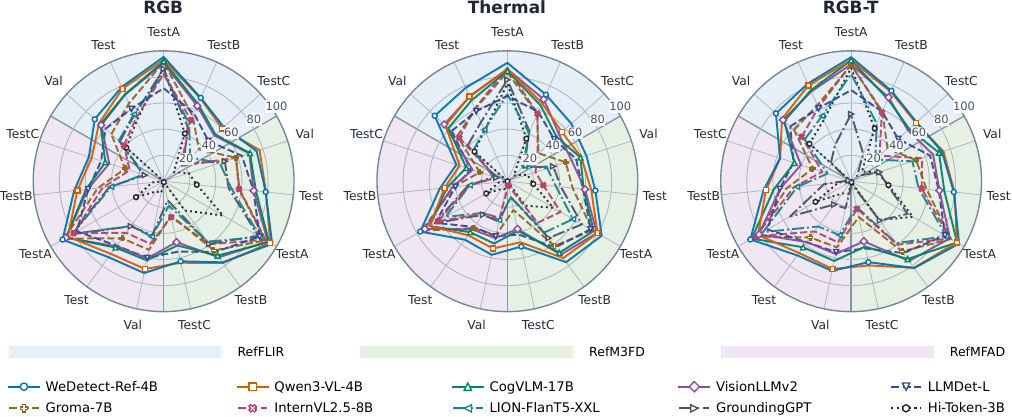}
		\vspace{-0.5cm}
		\captionof{figure}{Zero-shot performance of ten representative models across three datasets and three input modalities in terms of Acc@0.5.}
		\label{fig:fig1}
	\end{minipage}\par
	\vspace{12pt}
	\begin{minipage}{\textwidth}
		\noindent\makebox[\dimexpr(\textwidth-\columnsep)/2\relax][c]{{\large\bfseries Abstract}}\par
		\begin{multicols}{2}
			\itshape
			\noindent
			Recently, the research community has introduced RGB-Thermal (RGB-T) visual grounding to extend language-based referring expression comprehension across visible and thermal imagery.
			By combining complementary appearance and thermal cues, this task supports language-guided perception under challenging illumination and environmental conditions.
			Advances in multimodal large language models (MLLMs) have enabled increasingly capable visual understanding and spatial reasoning, yet a systematic assessment of their zero-shot RGB-T grounding capabilities remains unclear.
			To characterize these capabilities and their limits, we present RGBT-ZeroShot-Bench, a large-scale evaluation of 76 vision-language models, spanning general-purpose MLLMs and specialized grounding models, on RefFLIR, RefM3FD, and RefMFAD.
			We evaluate RGB-only, thermal-only, and joint RGB-T inputs without training on these datasets, reporting Acc@0.5 and Acc@0.7 on validation and test splits.
			For a fair and reproducible comparison, a common evaluation protocol preserves each model's inference settings across modalities and complements localization accuracy with single-GPU RGB inference efficiency measurements.
			Our results show that several models achieve strong zero-shot localization performance, while many exhibit substantial degradation in challenging scenarios.
			The benefits of thermal information vary across models and datasets, revealing limitations in cross-modal transfer and fusion.
			These findings provide empirical guidance for unsupervised RGB-T grounding, the construction of more challenging RGB-T grounding datasets, and the design of MLLM-based RGB-T grounding algorithms.
		\end{multicols}
	\end{minipage}\par
}
\makeatother
\begin{document}
	\maketitle

	\section{Introduction}
	\label{sec:intro}
	\indent \indent 
	RGB-T visual grounding is a challenging multimodal task that localizes an object described by natural language using visible and thermal images. Its difficulty lies in associating a single referring expression with heterogeneous visual evidence whose relevance and reliability vary across modalities and scenarios. Color and texture attributes can distinguish an object in RGB images yet become unavailable in thermal imagery, while thermal contrast can reveal objects whose appearance is obscured by poor illumination~\cite{11026040, 10.1145/3746027.3755841}. The model must therefore determine which linguistic attributes each modality supports, reconcile incomplete or conflicting evidence, and preserve spatial precision when identifying small targets or distinguishing similar distractors. These demands couple language understanding with modality-aware reasoning and accurate localization, making RGB-T grounding an important test of robust visual intelligence for autonomous driving and robotic perception~\cite{10.1007/978-3-031-73650-6_6, 11246758, NEURIPS2025_b80285c9, guo2026rovropendatasetlargescaledepthdataset}.
	
	Existing RGB-T grounding systems have been developed as task-specific models and evaluated after adaptation on the target training datasets~\cite{zhao2026rgbtgroundbench}. Their designs build on established visual-grounding pipelines, including CNN-based visual representations with language encoders and CLIP-based or transformer-based grounding models~\cite{li2022glip,zhao2024mmgroundingdino,xiao2024hivg,zhao2026rgbtgroundbench}. In parallel, multimodal large language models (MLLMs) have advanced general visual understanding and can generate spatial outputs from image-text inputs. RGBT-GroundBench takes an initial step toward evaluating this capability by testing a small set of representative MLLMs, including GLM-4.6V, GLM-4.6V-Flash, Kimi-K2.5, Qwen3.5-Plus, and Qwen3-VL-Plus, at resized and original image resolutions~\cite{zhao2026rgbtgroundbench}. However, this initial assessment does not systematically cover the broader community of general-purpose VLMs and specialized grounding models. Consequently, the relative strengths of existing models, their ability to transfer from RGB to thermal imagery, and the practical relationship between localization accuracy and inference efficiency remain insufficiently characterized.
	
	To investigate the above questions, we present \textbf{RGBT-ZeroShot-Bench}, a systematic evaluation of \textbf{76 vision--language models and grounding model configurations} on the three datasets. Our evaluation spans general-purpose MLLMs and specialized grounding models, enabling comparisons across different model families and grounding mechanisms. Specifically, we assess RGB-only, thermal-only, and paired RGB-T inputs without training or fine-tuning on the target datasets, and report Acc@0.5 and Acc@0.7 on the validation and test splits, including the specialized TestA, TestB, and TestC subsets. We further complement accuracy evaluation with single-GPU RGB inference efficiency measurements to examine the practical trade-offs involved in selecting a model. The study is organized around three questions: how well do existing models generalize to zero-shot RGB-T visual grounding; when does thermal information help or hinder localization; and how should accuracy be weighed against inference cost?
	
	Fig.~\ref{fig:fig1} previews the diversity of model behavior through the Acc@0.5 profiles of ten representative VLMs across the three datasets and input settings. Specifically, WeDetect-Ref-4B~\cite{fu2026wedetect} and Qwen3-VL-4B~\cite{bai2025qwen3vl} exhibit comparatively strong and broad performance profiles, whereas models such as Hi-Token-3B~\cite{zhu2026hitoken} show much more uneven behavior across datasets and subsets. Many models perform substantially better on TestA than on the low-light TestB and small-object TestC subsets, indicating that favorable performance on easier cases does not imply robust localization under demanding conditions. Thermal-only inputs generally yield lower accuracy than RGB inputs in this comparison, while paired RGB-T inputs bring model- and dataset-dependent changes rather than universal gains. These observations suggest that existing grounding ability does not automatically translate into effective use of thermal evidence.
	
	The main contributions of this technical report are summarized as follows:
	\begin{itemize}
		\item \textbf{Comprehensive zero-shot evaluation.}
		We evaluate 76 models, including general-purpose MLLMs and specialized visual grounding models, on RefFLIR, RefM3FD, and RefMFAD under RGB-only, thermal-only, and RGB-T inputs, reporting localization performance across standard validation and test splits and fine-grained categories.
		
		\item \textbf{Accuracy--efficiency analysis.}
		We complement grounding accuracy with RGB inference efficiency measurements on a single NVIDIA A100 GPU, providing a practical basis for assessing the trade-offs between localization accuracy and inference cost across existing models.
		
		\item \textbf{Limitations and empirical insights.}
		We find modality-dependent performance, inconsistent gains from paired inputs, and persistent difficulties on challenging subsets, providing empirical guidance for future research on thermal-domain transfer, zero-shot RGB-T grounding, and the construction of more challenging datasets.
	\end{itemize}
	
	\begin{table*}[t]
		\centering
		\caption{Taxonomy of the 76 evaluated model configurations. Each row groups
			methods with related design objectives or grounding mechanisms. Family
			variants share a method name, with their evaluated sizes listed where needed.}
		\label{tab:evaluated-models}
		\begingroup
		\setlength{\tabcolsep}{5pt}
		\renewcommand{\arraystretch}{1.06}
		\begin{tabularx}{\textwidth}{@{}>{\raggedright\arraybackslash}p{0.19\textwidth}
				>{\raggedright\arraybackslash}p{0.20\textwidth}
				>{\raggedright\arraybackslash}X@{}}
			\toprule
			\textbf{Category} & \textbf{Subcategory} & \textbf{Methods} \\
			\midrule
			\multirow[t]{3}{=}{\raggedright Grounding and unified vision models (7)}
			& Dedicated visual grounding
			& HiVG~\cite{xiao2024hivg}, OneRef~\cite{xiao2024oneref} \\
			\cmidrule(l){2-3}
			& Open-vocabulary detection and grounding
			& GLIP~\cite{li2022glip}, MM-GroundingDINO~\cite{zhao2024mmgroundingdino},
			LLMDet~\cite{fu2025llmdet} \\
			\cmidrule(l){2-3}
			& Multi-task vision models
			& APE~\cite{shen2024ape}, Florence-2~\cite{xiao2024florence2} \\
			\midrule
			\multirow[t]{4}{=}{\raggedright Grounding- and Perception-Oriented MLLMs (30)}
			& Region-level vision-language interaction
			& Kosmos-2~\cite{peng2024kosmos2}, Shikra~\cite{chen2023shikra},
			Ferret~\cite{you2024ferret}, PINK~\cite{xuan2024pink},
			NExT-Chat~\cite{zhang2024nextchat}, GroundingGPT~\cite{li2024groundinggpt},
			ASMv2~\cite{wang2024asmv2}, Migician~\cite{li2025migician},
			VPP-LLaVA~\cite{tang2026vppllava} \\
			\cmidrule(l){2-3}
			& Grounding foundations and efficient prediction
			& EGM~\cite{zhan2026egm}, GroundAnything~\cite{yu2026groundanything}, LOCUS~\cite{talha2026locus}, 
			GroundingPI~\cite{yu2026groundingpi}, LocateAnything~\cite{wang2026locateanything},
			Hi-Token~\cite{zhu2026hitoken}, IoU-PD~\cite{zhu2026ioupd},
			Jag~\cite{zhu2026jag}\\
			\cmidrule(l){2-3}
			& Grounding-oriented post-training
			&CogCoM-grounding-17B~\cite{qi2025cogcom}, RealVLG-R1-GSPO-Bbox-3B~\cite{li2026realvlgr1},
			CogVLM-grounding-generalist-17B~\cite{wang2024cogvlm},
			PR1-Grounding~\cite{yu2025perceptionr1}, VLM-R1-REC~\cite{shen2025vlmr1},
			Vision-R1-7B~\cite{zhan2026visionr1}, UniVG-R1~\cite{bai2025univgr1}, OP-HRG~\cite{mehrab2026ophrg} \\
			\cmidrule(l){2-3}
			& MLLMs for fine-grained perception
			& UFO-REC~\cite{tang2025ufo}, Artemis~\cite{tang2026artemis},
			Rex-Omni~\cite{jiang2026rexomni},
			VisionReasoner~\cite{liu2026visionreasoner}, WeVisOne-VL~\cite{liang2026wevisonevl} \\
			\midrule
			\multirow[t]{2}[4]{=}{\raggedright General-purpose and visual-reasoning MLLMs (29)}
			& General-purpose multimodal understanding
			& Qwen2-VL~\cite{wang2024qwen2vl}, Qwen2.5-VL~\cite{bai2025qwen25vl},
			Qwen3-VL (2B, 4B, 8B)~\cite{bai2025qwen3vl},
			Qwen3.5 (0.8B, 9B)~\cite{qwenteam2026qwen35}, Qwen3.8~\cite{qwenteam2026qwen38},
			InternVL2~\cite{opengvlab2024internvl2}, InternVL2.5~\cite{chen2024internvl25},
			InternVL3~\cite{zhu2025internvl3}, InternVL3.5~\cite{wang2025internvl35},
			DeepSeek-VL2~\cite{wu2024deepseekvl2}, Gemma4~\cite{gemmateam2026gemma4},
			GLM-4.6V-Flash~\cite{zai2025glm46vflash}, Keye-VL-1.5~\cite{yang2025keyevl15},
			LION~\cite{chen2024lion}, MiniCPM-V-4.5~\cite{yu2026minicpmv45},
			MiniGPT-v2~\cite{chen2023minigptv2}, Moondream3.1~\cite{moondream2026moondream31},
			LLaVA-OneVision-2~\cite{an2026llavaonevision2}, Ovis2.5~\cite{lu2025ovis25},
			SPHINX~\cite{lin2024sphinx}, Youtu-VL~\cite{wei2026youtuvl},
			Griffon-G~\cite{zhan2026griffong} \\
			\cmidrule(l){2-3}
			& Visual agents and grounded reasoning
			& CogAgent~\cite{hong2024cogagent}, DeepEyes~\cite{zheng2026deepeyes},
			TreeVGR~\cite{wang2026treevgr}, VisCoT~\cite{shao2024viscot} \\
			\midrule
			\multirow[t]{2}{=}{\raggedright Detector-augmented MLLM systems (10)}
			& External proposal pipelines
			& ChatRex~\cite{jiang2026chatrex}, RexSeek~\cite{jiang2025rexseek},
			VLX-Seek + WeDetect-Uni~\cite{omailab2026vlxseek15}, ObjEmbed~\cite{fu2026objembed},
			WeDetect-Ref~\cite{fu2026wedetect} \\
			\cmidrule(l){2-3}
			& Internally integrated detection and grounding
			& CoVLM~\cite{li2024covlm}, Groma~\cite{ma2024groma}, Lenna~\cite{wei2025lenna},
			LLaVA-Grounding~\cite{zhang2024llavagrounding},
			VisionLLMv2~\cite{wu2024visionllmv2} \\
			\bottomrule
		\end{tabularx}
		\endgroup
		\vspace{-0.2cm}
	\end{table*}
	
	\section{Evaluated Models}
	\label{sec:evaluated-models}
	
	\indent \indent The evaluated methods differ in how they produce a bounding box and in the role grounding plays in their design.
	We use these two criteria to organize the 76 configurations in Table~\ref{tab:evaluated-models}.
	Seven vision models perform grounding through a task-specific head, a detector, or a decoder shared across vision tasks.
	Among systems that use an MLLM, we distinguish ten that rely on a detector or region localizer to supply boxes at inference.
	We group these systems together regardless of the language model's other capabilities.
	We group the remaining 59 MLLMs by task scope. Of these, 30 are designed or adapted specifically for grounding or fine-grained perception. The other 29 support grounding as part of broader multimodal understanding or visual reasoning.
	We count variants within a model family separately.

	\subsection{Grounding and Unified Vision Models}
	\label{sec:models-vision}
	
	\indent \indent The vision models in this category incorporate grounding into their own prediction heads or decoders. We distinguish three subcategories by the tasks these components support.
	Dedicated visual grounding models predict a single box for the object described by an expression. Open-vocabulary detectors learn to match regions to both category names and referring expressions, allowing detection and grounding to share supervision.
	Unified visual perception models extend this approach to tasks with different outputs, such as segmentation or captioning.
	
	\subsubsection{Dedicated Visual Grounding Models}
	
	\indent \indent Early grounding models encoded the image and the referring expression separately before matching them. MAttNet~\cite{yu2018mattnet}, for example, used a CNN to extract region features and a bidirectional LSTM to encode the expression, then ranked candidate regions using cues about the subject, its location, and its relationships. TransVG~\cite{deng2021transvg} brought visual and textual tokens together via transformers and regressed box coordinates directly.
	More recent models adapt pretrained vision--language backbones to associate the words in an expression with specific parts of an image. 
	
    We evaluate two such models, HiVG-L~\cite{xiao2024hivg} and OneRef-L~\cite{xiao2024oneref}, which differ in how they use the expression to extract visual features for box regression.
    HiVG-L adapts CLIP by feeding text features into several layers of its image encoder. A learned token attends to the resulting visual and textual features, and a regression head maps that token to a bounding box.
    OneRef-L encodes image patches and words together in a single BEiT-3 transformer. It scores each patch by its similarity to the expression, then predicts the box from a weighted average of the patch features.

	\subsubsection{Open-Vocabulary Detection and Grounding}

	\indent \indent Object detection can be reformulated as phrase grounding by using category names as text queries and predicting a bounding box for each matching instance~\cite{li2022glip}. Therefore, object detection and visual grounding annotations can supervise the same region--text alignment objective, pairing boxes with category names in one case and with descriptive phrases in the other. Large-scale pretraining on both sources has yielded strong results in open-vocabulary object detection and referring expression grounding~\cite{li2022glip,zhao2024mmgroundingdino}.
	
	This report evaluates three representative models from this line of work, GLIP~\cite{li2022glip}, MM-GroundingDINO~\cite{zhao2024mmgroundingdino}, and LLMDet~\cite{fu2025llmdet}. GLIP fuses image and text features across encoder layers and scores regions by their alignment with individual words. MM-GroundingDINO provides an open training pipeline for Grounding DINO~\cite{liu2024groundingdino}, whose detector uses the expression to select the visual queries that its decoder refines into boxes. LLMDet extends detector training with a captioning objective: a language model generates short descriptions from region features and detailed captions from whole-image features. For referring expressions, the trained detector scores candidate boxes and uses spatial cues in the expression to refine their ranking.
	
	\subsubsection{Multi-Task Vision Models}
	
	\indent \indent Object detection and phrase grounding can share a box predictor. Extending the same model to segmentation or captioning requires it to produce pixel masks or sentences as well. The two models we evaluate illustrate how the choice of output representation affects grounding. One selects the region that best matches the phrase, while the other generates the coordinates of the target box.

    APE~\cite{shen2024ape} treats individual objects and connected regions of background classes as instances. Its decoder produces object embeddings from which the model predicts boxes and masks. For detection, APE scores each region against the embedding of a category name. For grounding, it uses the embedding of the entire referring expression. In our evaluation, we retain the box of the highest-scoring instance.
    Florence-2~\cite{xiao2024florence2} uses a task prompt to specify the sequence its decoder should generate. The same decoder that produces words for image captioning generates location tokens for phrase grounding. Four such tokens encode the coordinates of two opposite corners of a bounding box.

	\subsection{Grounding- and Perception-Oriented MLLMs}
	\label{sec:models-specialists}
	
	\indent \indent Grounding- and perception-oriented MLLMs make spatial prediction a central part of multimodal language modeling. This specialization can take the form of an architecture designed to refer to individual regions or a version of a broader model trained specifically for grounding. Given the overlap among these research directions, we group the 30 models in Table 1 into four subcategories according to their primary contributions. Region-level vision–language interaction methods establish explicit correspondences between linguistic expressions and image regions. Grounding foundations and efficient prediction methods focus on learning spatial representations and decoding coordinates efficiently. Grounding-oriented post-training specializes pretrained MLLMs through additional supervision or feedback. Unified fine-grained perception models integrate grounding with other perceptual tasks.
	
	\subsubsection{Region-Level Vision-Language Interaction}
	
    \indent \indent These methods explicitly link phrases to image regions. A model may use this link to interpret region-specific instructions, describe a selected region, or locate an object from text. The nine methods differ in how they learn and represent this correspondence. Kosmos-2~\cite{peng2024kosmos2} links a span of text to a box encoded by location tokens. Shikra~\cite{chen2023shikra} accepts and produces numerical coordinates within ordinary dialogue. Ferret~\cite{you2024ferret} represents a region supplied by the user through both its coordinates and visual features sampled from within it, accommodating points, boxes, and free-form shapes. NExT-Chat~\cite{zhang2024nextchat} produces a location embedding that a decoder can turn into a box or a mask.

    Other methods enrich the spatial information available to the model or extend what an expression can refer to. PINK~\cite{xuan2024pink} constructs referring expressions from existing object annotations and tunes the visual encoder on the resulting instructions. VPP-LLaVA~\cite{tang2026vppllava} introduces spatial information into the image representation through a learned global coordinate reference and local position-aware queries. GroundingGPT~\cite{li2024groundinggpt} learns from annotations at different granularities to locate regions in images and moments in videos. ASMv2~\cite{wang2024asmv2} links localization to dialogue about relations between objects. Migician~\cite{li2025migician} extends the scope of a reference across images, training on instructions whose interpretation can depend on more than one image.

	\subsubsection{Grounding Foundations and Efficient Prediction}
	
	\indent \indent A bounding box has four related coordinates, yet a generative model may spend several decoding steps producing each one. This has motivated work on both the geometric information a model learns during training and the computation needed to recover a box at inference. Among the models we evaluate, GroundingPI~\cite{yu2026groundingpi} learns a common vocabulary of quantized coordinates for points and boxes through spatial pretraining and subsequent fine-tuning. Hi-Token~\cite{zhu2026hitoken} makes the geometry of individual digits explicit by encoding each digit's axis and decimal place in its token. IoU-PD~\cite{zhu2026ioupd} changes the supervision for coordinate generation. During training, a teacher sees the target box drawn on the image and guides a student that sees the original image and expression. The student predicts coordinates on its own at inference.
	
	A second set of methods changes how much computation goes into a prediction. EGM~\cite{zhan2026egm} trades model size against generation length by allowing a smaller language model to generate more tokens per grounding request. LocateAnything~\cite{wang2026locateanything} decodes the coordinates of each box together in one step, while GroundAnything~\cite{yu2026groundanything} refines blocks of spatial predictions in parallel through iterative denoising. Jag~\cite{zhu2026jag} uses a regression head to read all four coordinates from the final input-token representation in one forward pass. LOCUS~\cite{talha2026locus} combines regression and generation: a head drafts the box, then the same model checks and refines its coordinates in token form.

	\subsubsection{Grounding-Oriented Post-Training}
	
	\indent \indent A pretrained MLLM can learn to associate expressions with target regions through additional supervision or rewards. For two of the eight models in this group, the specialization lies in the choice of checkpoint. We evaluate the grounding variants of two multitask models, CogCoM-grounding-17B~\cite{qi2025cogcom} and CogVLM-grounding-generalist-17B~\cite{wang2024cogvlm}. CogCoM trains the model to use the results of visual operations, such as locating an object or zooming in, as evidence for a subsequent reasoning step. CogVLM integrates image features into a pretrained language model through a trainable visual expert in its transformer layers.

    The other six methods differ in how they use reinforcement learning to reward accurate spatial predictions. PR1-Grounding~\cite{yu2025perceptionr1} comes from Perception-R1, which studies how task-specific rewards guide reinforcement learning. VLM-R1-REC~\cite{shen2025vlmr1} derives rule-based rewards from visual annotations. Vision-R1-7B~\cite{zhan2026visionr1} uses visual feedback to score predictions and progressively refines the reward criteria during reinforcement learning. UniVG-R1~\cite{bai2025univgr1} first learns from annotated grounding traces, then uses reinforcement learning with weights adjusted for example difficulty. OP-HRG~\cite{mehrab2026ophrg} assigns rewards as the model locates the parent object, identifies the requested part, and checks its prediction. RealVLG-R1-GSPO-Bbox~\cite{li2026realvlgr1} applies reinforcement fine-tuning to language-guided robotic perception, including localization and grasp prediction.

	\subsubsection{MLLMs for Fine-Grained Perception}
	
	\indent \indent Fine-grained perception can require an MLLM to mark a point on an object, draw a box around it, or trace its outline. Three of the five models in this group focus on how language models encode such predictions in output tokens. Rex-Omni~\cite{jiang2026rexomni} uses one of 1,000 discrete tokens per coordinate for pointing, object detection, and keypoint localization. Segmentation requires a further step to identify which pixels belong to each object. UFO~\cite{tang2025ufo} generates box coordinates as text and predicts masks by matching mask token embeddings to image features. We evaluate the UFO-InternVL2.5-8B checkpoint fine-tuned for referring expression comprehension. WeVisOne-VL~\cite{liang2026wevisonevl} uses a special object token to invoke a lightweight pixel decoder that produces an instance mask or an alpha matte.

    The other two models focus on reasoning about objects across tasks. Artemis~\cite{tang2026artemis} pairs an object label with a bounding box at each reasoning step, making intermediate predictions verifiable. Its policy, trained on detection and grounding, generalizes to counting. VisionReasoner~\cite{liu2026visionreasoner} rewards correct output formatting and accurate predictions of boxes and center points for multiple objects. The resulting model supports detection, segmentation, and counting.

	\subsection{General-Purpose and Reasoning MLLMs}
	\label{sec:models-general}
	
	\indent \indent General-purpose MLLMs are designed for broad multimodal understanding. Grounding is one of their capabilities alongside image description, question answering, and document interpretation.
    We divide the 29 models in this category according to the role of localization.
    For 25 general-purpose models, a bounding box is one possible response to a user's instruction.
    The other four use grounding to pursue a further goal. An agent can act on a control it has located, and a reasoning model can use a region to justify its answer.

	\subsubsection{General-Purpose MLLMs}
	
	\indent \indent A single multimodal model can be asked to describe a scene, answer a question, or locate a particular object. In 2023, MiniGPT-v2~\cite{chen2023minigptv2} used a distinct identifier for each task during instruction tuning to distinguish these requests. Qwen and InternVL together account for 12 of the 25 configurations in this group. Within the Qwen family, Qwen2-VL~\cite{wang2024qwen2vl} allocates visual tokens according to image resolution, Qwen2.5-VL~\cite{bai2025qwen25vl} supports localization by box or point, and Qwen3-VL~\cite{bai2025qwen3vl} uses features from several layers of the vision transformer. We evaluate three sizes of Qwen3-VL, two sizes of Qwen3.5~\cite{qwenteam2026qwen35}, and the Qwen3.8-27B~\cite{qwenteam2026qwen38}.
	As for InternVL, we evaluate an 8B checkpoint from each of four generations. InternVL2.5~\cite{chen2024internvl25} retains the architecture of InternVL2~\cite{opengvlab2024internvl2} and studies how data, model scale, and test-time computation affect capabilities including grounding. InternVL3~\cite{zhu2025internvl3} brings multimodal samples and text-only corpora into a single pretraining stage. InternVL3.5~\cite{wang2025internvl35} introduces two-stage reinforcement learning for reasoning and a router for adaptive visual resolution.
	
	Other generalists illustrate different ways of preserving the detail needed to distinguish one object from another. SPHINX~\cite{lin2024sphinx} combines image features at several scales, while LION~\cite{chen2024lion} complements features learned from region-level tasks with tags that describe the whole image. DeepSeek-VL2~\cite{wu2024deepseekvl2} adapts image tiling to the aspect ratio, and Ovis2.5~\cite{lu2025ovis25} encodes images at their native resolutions. For models that also handle video, the cost of retaining detail extends across frames. MiniCPM-V-4.5~\cite{yu2026minicpmv45} compresses images and video with a shared 3D resampler. LLaVA-OneVision-2~\cite{an2026llavaonevision2} uses windowed attention at native resolution and distributes video tokens according to motion and changes in the compressed stream. Keye-VL-1.5~\cite{yang2025keyevl15} devotes higher resolution to changing scenes and broader temporal coverage to relatively static ones.
	
	Beyond the visual encoder, both training and the user interface shape how spatial tasks fit into a general-purpose model. Griffon-G~\cite{zhan2026griffong} curates multitask data to train localization and question answering together. Youtu-VL~\cite{wei2026youtuvl} makes visual details part of the learning signal by training its autoregressive model to predict visual tokens as well as text. At inference, Gemma4~\cite{gemmateam2026gemma4} supports an optional reasoning trace, while the GLM-4.6V family~\cite{zai2025glm46vflash} supports native tool use. We evaluate Gemma4-E4B-it and use the non-thinking mode of GLM-4.6V-Flash. Moondream3.1~\cite{moondream2026moondream31} exposes separate operations for captioning, answering questions, pointing, and detection. Our evaluation passes the referring expression directly to its detection interface.

	\subsubsection{Visual Agents and Grounded Reasoning}
	
	\indent \indent For a visual agent, locating a region can determine the next action. CogAgent~\cite{hong2024cogagent} combines low- and high-resolution image encoders to read small text and identify controls in screenshots for interface navigation. For DeepEyes~\cite{zheng2026deepeyes}, the action is perceptual. Reinforcement learning trains the model to use its own grounding capability to seek evidence as it reasons about an image.
	
	For models that answer questions about a scene, a region can also show what supports the answer. In VisCoT~\cite{shao2024viscot}, each annotated box marks a region needed to answer a question. A multi-turn procedure lets the model revisit that region as it works toward an answer. TreeVGR~\cite{wang2026treevgr} uses reinforcement learning to supervise localization and reasoning jointly, so that a prediction about the relations between objects can be traced back to the regions involved.

	\subsection{Detector-Augmented MLLM Systems}
	\label{sec:models-detector-augmented}
	
	\indent \indent Detector-augmented MLLM systems pair a language model that interprets the referring expression with a detector or grounding module that localizes objects. We divide these systems in Table~\ref{tab:evaluated-models} into two groups according to how these components interact. In five systems, an external detector supplies candidate boxes, and the language model selects the one that best matches the expression. The other five integrate localization into the model itself. A region localizer can encode individual objects as visual tokens that the language model can refer to, while a grounding decoder can use the language model's hidden states to locate the object.
	
	\subsubsection{External Proposal Pipelines}
	
	\indent \indent With external proposals, the detector determines which regions are available, and the referring expression determines which one to select. ChatRex~\cite{jiang2026chatrex} illustrates this division. A universal proposal network supplies the boxes, and the language model returns the index of the matching box. RexSeek~\cite{jiang2025rexseek} similarly selects among boxes supplied by GroundingDINO. For VLX-Seek-1.5~\cite{omailab2026vlxseek15}, its public version uses WeDetect-Base-Uni for proposals in place of the internal proposal network. ObjEmbed~\cite{fu2026objembed} ranks candidates by combining the similarity between an object embedding and the expression with a predicted IoU that estimates the quality of the box. WeDetect-Ref~\cite{fu2026wedetect} treats selection as object classification, scoring the WeDetect-Uni proposals against the expression in a single forward pass.

	\subsubsection{Internally Integrated Detection and Grounding}
	
	\indent \indent These frameworks differ in where localization enters the computation. Groma~\cite{ma2024groma} localizes regions during visual tokenization and encodes each as a region token that the language model can reference in its response. CoVLM~\cite{li2024covlm} introduces an exchange during decoding. A communication token prompts the detector to find regions relevant to the text generated so far, and their features feed back into the language model. In Lenna~\cite{wei2025lenna}, the hidden state of a detection token guides GroundingDINO to the object described by the expression. LLaVA-Grounding~\cite{zhang2024llavagrounding} projects language grounding features into its OpenSeeD grounding module ~\cite{Zhang_2023_ICCV}, which employs these features and the image to predict boxes or masks. VisionLLMv2~\cite{wu2024visionllmv2} extends this principle to multiple tasks. Its \emph{super link} passes task information from the language model to a specialized decoder, with GroundingDINO handling referring expressions.

	\begin{figure*}[t]
		\centering
		\includegraphics[width=\linewidth]{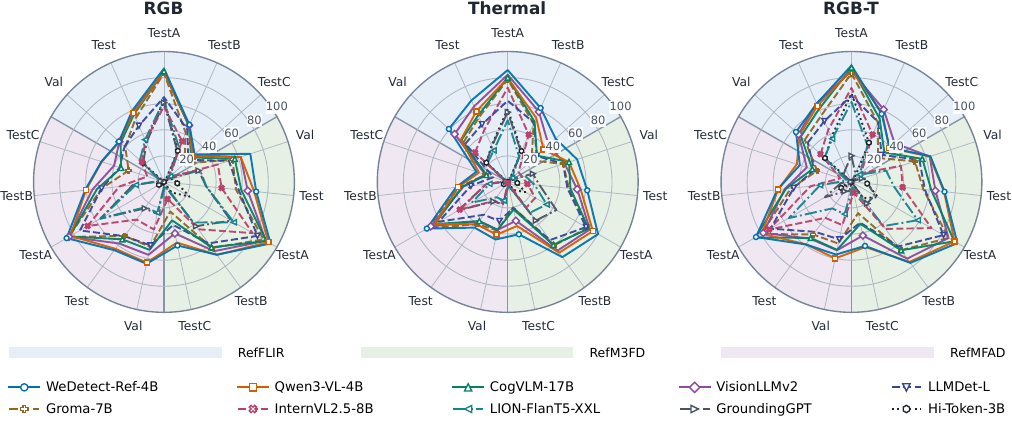}
		\captionof{figure}{Zero-shot performance of ten representative models across three datasets and three input modalities in terms of Acc@0.7.}
		\label{fig:fig2}
	\end{figure*}
	
	\section{Zero-shot Grounding Results}
	\label{sec:zero-shot-results}
	\subsection{Implementation Details}
	\label{sec:implementation-details}
	\indent \indent We evaluate each method with its released checkpoint and inference settings, keeping all model parameters frozen. If the released code provides an official referring-expression prompt, we use that template. For a model with no author-provided grounding prompt, we use the
	unified single-target fallback, which is also the prompt selected for Qwen evaluations: \emph{Locate the object that matches the description ``\{ref\_sentence\}'' in the image. Report bbox coordinates in JSON format.}
	Models whose native interface accepts text or detections directly retain that interface. 
	We load RGB and thermal images at their original spatial
	dimensions.\footnote{\href{https://huggingface.co/datasets/JiawenXi/RGBT-Ground-Dataset/}{RGBT-GroundBench on Hugging Face.}} We then follow each method's native preprocessing rules
	for resizing, cropping, padding, tiling, and pixel or token limits. For all 76 methods, we represent each thermal image with three identical channels before preprocessing. For RGB-T evaluation, each method's frozen visual components process the RGB and thermal inputs separately.
	We sum their corresponding feature maps, projected visual tokens, or
	intermediate vision representations elementwise at the verified fusion point
	for that architecture, then continue through its original localization path.
	This benchmark-side adaptation adds no trainable parameters and changes no
	model weights. We retain each method's accepted precision, decoding settings,
	and box-parsing convention. Parsed boxes are
	mapped to the source-image coordinates before scoring, and unparseable
	outputs count as misses.
	Acc@0.5 and Acc@0.7 denote the percentages of expressions for which the predicted box has an IoU of at least 0.5 and 0.7, respectively, with the ground-truth box.
	
	Efficiency measurements use a single NVIDIA A100-SXM4-80GB GPU with a batch size of 1. We first run 20 warm-up samples from RefFLIR/train whose images do not occur in RefFLIR/test, then measure one complete pass over the 2,104 RefFLIR/test requests. 
	Model loading and warm-up are excluded from request latency. We report median and 95th-percentile latency and compute
	FPS as the number of requests divided by their summed inference time. Peak device memory is sampled through NVML at a target interval of 10 ms. For computation, we profile the first RefFLIR/test sample and report profiler-supported multiply--accumulate (MAC) counts at two FLOPs per MAC.
	Separate elementwise additions and multiplications are excluded.
	Parameter counts are measured from the evaluated checkpoint.
	
	\newcommand{\RGBTResultSplits}{Val & Test & \shortstack{Test\\A} & \shortstack{Test\\B} & \shortstack{Test\\C}}
	\newcommand{\RGBTResultHeader}{%
		\toprule
		& & \multicolumn{5}{c}{\textbf{RefFLIR}}
		& \multicolumn{5}{c}{\textbf{RefM3FD}}
		& \multicolumn{5}{c}{\textbf{RefMFAD}} \\
		\cmidrule(lr){3-7}\cmidrule(lr){8-12}\cmidrule(lr){13-17}
		\textbf{Method} & \textbf{Release} & \RGBTResultSplits & \RGBTResultSplits & \RGBTResultSplits \\
		\midrule
	}
	\newcommand{\RGBTResultFormat}{%
		\small
		\renewcommand{\arraystretch}{0.88}%
		\setlength{\tabcolsep}{0.5pt}%
		\setlength{\aboverulesep}{1.5pt}%
		\setlength{\belowrulesep}{1.5pt}%
	}
	
	\begin{table*}[p]
		\centering
		\caption{Zero-shot visual grounding results on RefFLIR, RefM3FD, and RefMFAD using RGB input, measured by Acc@0.5 (\%).}
		\label{tab:grounding-rgb-50}
		\RGBTResultFormat
\begin{tabularx}{\textwidth}{@{}>{\raggedright\arraybackslash}p{1.65in}@{\hspace{1pt}}c@{\hspace{4pt}}*{15}{>{\centering\arraybackslash}X}@{}}
			\RGBTResultHeader
			GLIP-L~\cite{li2022glip} & 2022-06 & 44.9 & 50.1 & 63.0 & 41.1 & 37.3 & 48.2 & 49.2 & 72.0 & 45.3 & 31.0 & 47.5 & 47.1 & 68.2 & 44.0 & 32.5 \\
			Kosmos-2~\cite{peng2024kosmos2} & 2023-06 & 39.3 & 50.6 & 75.3 & 43.4 & 21.3 & 41.1 & 45.7 & 72.1 & 50.9 & 18.8 & 40.2 & 39.7 & 68.6 & 38.1 & 19.0 \\
			Shikra-7B~\cite{chen2023shikra} & 2023-06 & 45.6 & 55.5 & 85.8 & 44.7 & 23.7 & 48.8 & 51.5 & 86.5 & 54.8 & 18.6 & 43.2 & 44.9 & 82.5 & 42.7 & 20.2 \\
			Ferret-13B~\cite{you2024ferret} & 2023-10 & 45.7 & 57.6 & 87.5 & 48.4 & 25.3 & 53.0 & 54.0 & 90.6 & 60.7 & 17.7 & 45.1 & 43.9 & 85.9 & 45.1 & 20.2 \\
			MiniGPT-v2~\cite{chen2023minigptv2} & 2023-10 & 44.2 & 52.8 & 81.8 & 45.3 & 20.2 & 44.0 & 49.0 & 81.6 & 57.1 & 15.4 & 42.6 & 43.6 & 78.8 & 40.4 & 19.1 \\
			PINK~\cite{xuan2024pink} & 2023-10 & 41.9 & 52.2 & 84.5 & 41.1 & 19.6 & 45.2 & 49.7 & 83.3 & 58.7 & 14.7 & 40.3 & 39.9 & 82.3 & 37.0 & 11.2 \\
			CogVLM-17B~\cite{wang2024cogvlm} & 2023-11 & 65.3 & 72.9 & 91.9 & 64.8 & 53.5 & 69.6 & 71.2 & 93.3 & 70.5 & 50.4 & 62.0 & 62.8 & 86.4 & 59.9 & 47.0 \\
			Florence-2-large-ft~\cite{xiao2024florence2} & 2023-11 & 43.9 & 47.0 & 60.1 & 38.4 & 36.9 & 47.0 & 48.3 & 64.6 & 45.2 & 34.7 & 48.8 & 49.7 & 64.6 & 48.7 & 37.1 \\
\bottomrule
		\end{tabularx}
	\end{table*}
	
	\begin{table*}[p]
		\centering
		\caption{Zero-shot visual grounding results on RefFLIR, RefM3FD, and RefMFAD using thermal (T) input, measured by Acc@0.5 (\%).}
		\label{tab:grounding-thermal-50}
		\RGBTResultFormat
		\begin{tabularx}{\textwidth}{@{}>{\raggedright\arraybackslash}p{1.65in}@{\hspace{1pt}}c@{\hspace{4pt}}*{15}{>{\centering\arraybackslash}X}@{}}
			\RGBTResultHeader
			GLIP-L~\cite{li2022glip} & 2022-06 & 43.3 & 45.8 & 55.9 & 41.4 & 34.1 & 33.9 & 38.7 & 59.5 & 39.5 & 20.9 & 29.9 & 31.3 & 52.3 & 29.0 & 17.6 \\
			Kosmos-2~\cite{peng2024kosmos2} & 2023-06 & 37.0 & 47.7 & 72.4 & 45.2 & 18.3 & 36.9 & 41.7 & 60.3 & 52.2 & 18.9 & 32.9 & 30.9 & 58.6 & 29.4 & 12.0 \\
			Shikra-7B~\cite{chen2023shikra} & 2023-06 & 35.9 & 43.7 & 68.5 & 37.7 & 18.0 & 31.5 & 38.0 & 61.1 & 47.5 & 11.6 & 29.9 & 28.0 & 55.8 & 26.0 & 9.7 \\
			Ferret-13B~\cite{you2024ferret} & 2023-10 & 41.9 & 48.4 & 77.1 & 44.8 & 15.2 & 37.5 & 43.5 & 72.7 & 54.6 & 10.7 & 35.3 & 34.4 & 71.6 & 32.6 & 9.4 \\
			MiniGPT-v2~\cite{chen2023minigptv2} & 2023-10 & 41.4 & 46.7 & 74.6 & 39.4 & 14.6 & 31.0 & 39.4 & 63.3 & 48.6 & 12.0 & 34.2 & 33.2 & 65.0 & 30.7 & 11.9 \\
			PINK~\cite{xuan2024pink} & 2023-10 & 37.5 & 43.5 & 72.6 & 37.7 & 11.7 & 35.7 & 38.1 & 61.2 & 50.2 & 9.6 & 30.3 & 29.5 & 66.7 & 26.8 & 5.1 \\
			CogVLM-17B~\cite{wang2024cogvlm} & 2023-11 & 60.9 & 67.8 & 84.6 & 63.3 & 50.7 & 58.9 & 58.8 & 76.4 & 67.8 & 38.8 & 48.9 & 48.4 & 68.8 & 46.6 & 33.1 \\
			Florence-2-large-ft~\cite{xiao2024florence2} & 2023-11 & 43.8 & 48.7 & 56.5 & 44.5 & 43.8 & 39.3 & 41.1 & 53.0 & 46.1 & 28.2 & 34.5 & 34.6 & 51.7 & 33.5 & 21.1 \\
\bottomrule
		\end{tabularx}
	\end{table*}
	
	\begin{table*}[p]
		\centering
		\caption{Zero-shot visual grounding results on RefFLIR, RefM3FD, and RefMFAD using RGB-T input, measured by Acc@0.5 (\%).}
		\label{tab:grounding-rgbt-50}
		\RGBTResultFormat
		\begin{tabularx}{\textwidth}{@{}>{\raggedright\arraybackslash}p{1.65in}@{\hspace{1pt}}c@{\hspace{4pt}}*{15}{>{\centering\arraybackslash}X}@{}}
			\RGBTResultHeader
			GLIP-L~\cite{li2022glip} & 2022-06 & 46.1 & 49.0 & 60.6 & 41.3 & 36.6 & 45.2 & 45.8 & 69.5 & 43.1 & 27.1 & 42.5 & 41.9 & 64.3 & 38.7 & 27.6 \\
			Kosmos-2~\cite{peng2024kosmos2} & 2023-06 & 41.1 & 50.3 & 73.6 & 47.3 & 21.4 & 38.1 & 44.7 & 67.7 & 52.7 & 19.9 & 37.3 & 36.8 & 64.3 & 35.3 & 16.8 \\
			Shikra-7B~\cite{chen2023shikra} & 2023-06 & 46.5 & 55.1 & 82.3 & 46.9 & 25.7 & 45.2 & 51.6 & 83.2 & 59.2 & 19.9 & 40.8 & 42.8 & 77.6 & 40.1 & 19.7 \\
			Ferret-13B~\cite{you2024ferret} & 2023-10 & 48.8 & 57.1 & 86.4 & 52.8 & 24.1 & 46.4 & 52.5 & 86.9 & 61.0 & 16.9 & 44.2 & 44.5 & 82.5 & 42.4 & 17.7 \\
			MiniGPT-v2~\cite{chen2023minigptv2} & 2023-10 & 43.3 & 48.5 & 74.9 & 43.3 & 17.1 & 38.1 & 46.3 & 74.4 & 56.3 & 14.9 & 39.1 & 38.4 & 73.6 & 35.3 & 14.5 \\
			PINK~\cite{xuan2024pink} & 2023-10 & 43.8 & 52.8 & 84.2 & 45.8 & 18.1 & 45.8 & 49.1 & 80.4 & 59.9 & 14.4 & 39.7 & 40.2 & 82.6 & 37.6 & 11.7 \\
			CogVLM-17B~\cite{wang2024cogvlm} & 2023-11 & 68.9 & 76.2 & 92.7 & 69.1 & 59.9 & 70.8 & 71.9 & 93.8 & 73.8 & 51.2 & 62.5 & 62.6 & 88.0 & 59.6 & 45.8 \\
			Florence-2-large-ft~\cite{xiao2024florence2} & 2023-11 & 47.0 & 49.0 & 57.8 & 43.8 & 43.1 & 45.8 & 46.3 & 59.4 & 47.7 & 33.7 & 43.3 & 43.9 & 59.4 & 42.6 & 30.8 \\
\bottomrule
		\end{tabularx}
	\end{table*}
	
	\begin{table*}[p]
		\centering
		\caption{Zero-shot visual grounding results on RefFLIR, RefM3FD, and RefMFAD using RGB input, measured by Acc@0.7 (\%).}
		\label{tab:grounding-rgb-70}
		\RGBTResultFormat
		\begin{tabularx}{\textwidth}{@{}>{\raggedright\arraybackslash}p{1.65in}@{\hspace{1pt}}c@{\hspace{4pt}}*{15}{>{\centering\arraybackslash}X}@{}}
			\RGBTResultHeader
			GLIP-L~\cite{li2022glip} & 2022-06 & 29.4 & 35.9 & 56.6 & 29.1 & 14.5 & 39.9 & 39.6 & 69.5 & 37.9 & 14.2 & 36.2 & 36.3 & 65.9 & 34.2 & 16.3 \\
			Kosmos-2~\cite{peng2024kosmos2} & 2023-06 & 20.2 & 32.0 & 57.2 & 26.4 & 3.2 & 25.6 & 31.1 & 56.3 & 37.6 & 4.7 & 25.0 & 24.5 & 54.1 & 23.2 & 4.6 \\
			Shikra-7B~\cite{chen2023shikra} & 2023-06 & 26.8 & 33.0 & 60.3 & 24.2 & 5.3 & 25.6 & 33.0 & 64.0 & 35.5 & 4.3 & 26.9 & 26.9 & 60.7 & 25.0 & 4.6 \\
			Ferret-13B~\cite{you2024ferret} & 2023-10 & 25.3 & 38.4 & 68.3 & 29.5 & 6.7 & 31.5 & 38.3 & 71.8 & 45.3 & 4.2 & 27.9 & 28.2 & 71.5 & 28.9 & 5.8 \\
			MiniGPT-v2~\cite{chen2023minigptv2} & 2023-10 & 24.5 & 33.6 & 60.7 & 26.1 & 4.2 & 27.4 & 33.6 & 61.8 & 41.4 & 3.6 & 28.2 & 28.0 & 63.4 & 25.3 & 4.8 \\
			PINK~\cite{xuan2024pink} & 2023-10 & 22.2 & 34.7 & 64.8 & 23.8 & 3.4 & 24.4 & 32.7 & 59.8 & 42.8 & 2.2 & 22.5 & 24.2 & 60.2 & 21.7 & 1.1 \\
			CogVLM-17B~\cite{wang2024cogvlm} & 2023-11 & 44.7 & 56.7 & 84.8 & 47.0 & 28.1 & 57.1 & 59.6 & 90.6 & 62.0 & 30.1 & 53.3 & 54.4 & 83.7 & 51.5 & 34.6 \\
			Florence-2-large-ft~\cite{xiao2024florence2} & 2023-11 & 27.5 & 33.7 & 53.8 & 25.0 & 16.1 & 40.5 & 37.8 & 61.1 & 37.0 & 17.3 & 38.5 & 39.7 & 61.9 & 38.8 & 22.4 \\
\bottomrule
		\end{tabularx}
	\end{table*}
	
	\begin{table*}[p]
		\centering
		\caption{Zero-shot visual grounding results on RefFLIR, RefM3FD, and RefMFAD using thermal (T) input, measured by Acc@0.7 (\%).}
		\label{tab:grounding-thermal-70}
		\RGBTResultFormat
		\begin{tabularx}{\textwidth}{@{}>{\raggedright\arraybackslash}p{1.65in}@{\hspace{1pt}}c@{\hspace{4pt}}*{15}{>{\centering\arraybackslash}X}@{}}
			\RGBTResultHeader
			GLIP-L~\cite{li2022glip} & 2022-06 & 30.6 & 34.9 & 51.4 & 32.2 & 16.2 & 31.0 & 29.9 & 54.5 & 33.5 & 6.8 & 21.3 & 22.1 & 50.3 & 19.6 & 5.0 \\
			Kosmos-2~\cite{peng2024kosmos2} & 2023-06 & 23.4 & 31.8 & 56.2 & 28.9 & 2.8 & 23.2 & 25.7 & 41.4 & 37.9 & 3.6 & 18.8 & 17.8 & 44.0 & 15.8 & 1.8 \\
			Shikra-7B~\cite{chen2023shikra} & 2023-06 & 19.9 & 27.1 & 49.2 & 22.0 & 3.6 & 16.7 & 22.9 & 39.1 & 31.8 & 2.4 & 15.6 & 14.6 & 35.1 & 13.1 & 1.9 \\
			Ferret-13B~\cite{you2024ferret} & 2023-10 & 26.3 & 32.4 & 56.8 & 29.8 & 3.5 & 25.6 & 28.5 & 49.8 & 39.4 & 2.2 & 20.5 & 21.1 & 50.4 & 19.5 & 2.0 \\
			MiniGPT-v2~\cite{chen2023minigptv2} & 2023-10 & 24.2 & 30.6 & 55.4 & 26.4 & 1.9 & 16.1 & 24.3 & 42.7 & 33.5 & 1.8 & 20.9 & 20.4 & 47.3 & 19.0 & 2.4 \\
			PINK~\cite{xuan2024pink} & 2023-10 & 21.5 & 29.5 & 54.1 & 24.2 & 2.1 & 18.5 & 23.9 & 39.3 & 36.6 & 1.6 & 17.8 & 17.1 & 44.9 & 15.1 & 0.8 \\
			CogVLM-17B~\cite{wang2024cogvlm} & 2023-11 & 47.9 & 55.8 & 79.9 & 50.6 & 30.2 & 49.4 & 48.4 & 71.7 & 59.6 & 21.6 & 37.5 & 37.0 & 64.8 & 35.0 & 17.2 \\
			Florence-2-large-ft~\cite{xiao2024florence2} & 2023-11 & 28.8 & 36.7 & 52.0 & 31.6 & 23.3 & 31.5 & 30.4 & 47.2 & 38.8 & 11.6 & 23.3 & 23.9 & 47.8 & 22.9 & 6.6 \\
\bottomrule
		\end{tabularx}
	\end{table*}
	
	\begin{table*}[p]
		\centering
		\caption{Zero-shot visual grounding results on RefFLIR, RefM3FD, and RefMFAD using RGB-T input, measured by Acc@0.7 (\%).}
		\label{tab:grounding-rgbt-70}
		\RGBTResultFormat
		\begin{tabularx}{\textwidth}{@{}>{\raggedright\arraybackslash}p{1.65in}@{\hspace{1pt}}c@{\hspace{4pt}}*{15}{>{\centering\arraybackslash}X}@{}}
			\RGBTResultHeader
			GLIP-L~\cite{li2022glip} & 2022-06 & 32.1 & 35.7 & 54.6 & 31.7 & 15.2 & 38.7 & 36.8 & 66.5 & 36.7 & 11.2 & 32.5 & 31.5 & 62.1 & 29.4 & 11.8 \\
			Kosmos-2~\cite{peng2024kosmos2} & 2023-06 & 22.5 & 32.9 & 57.1 & 30.9 & 3.1 & 23.2 & 29.6 & 51.1 & 38.6 & 5.0 & 23.4 & 22.7 & 51.1 & 21.1 & 4.0 \\
			Shikra-7B~\cite{chen2023shikra} & 2023-06 & 27.3 & 34.4 & 59.6 & 27.7 & 7.3 & 25.0 & 33.3 & 60.6 & 40.6 & 4.5 & 24.2 & 25.4 & 58.2 & 23.2 & 5.0 \\
			Ferret-13B~\cite{you2024ferret} & 2023-10 & 28.5 & 37.1 & 64.8 & 31.1 & 6.7 & 29.8 & 34.9 & 62.8 & 44.4 & 4.1 & 27.0 & 27.4 & 63.0 & 25.4 & 4.3 \\
			MiniGPT-v2~\cite{chen2023minigptv2} & 2023-10 & 21.4 & 27.4 & 49.3 & 22.2 & 3.0 & 17.9 & 28.3 & 50.7 & 37.0 & 2.5 & 24.0 & 23.3 & 52.2 & 21.9 & 3.4 \\
			PINK~\cite{xuan2024pink} & 2023-10 & 25.3 & 36.3 & 66.1 & 29.7 & 4.2 & 28.0 & 33.2 & 58.4 & 45.3 & 2.3 & 22.9 & 24.6 & 59.7 & 21.9 & 1.4 \\
			CogVLM-17B~\cite{wang2024cogvlm} & 2023-11 & 52.1 & 61.2 & 87.7 & 53.1 & 33.9 & 57.1 & 61.6 & 91.1 & 64.8 & 32.9 & 53.3 & 53.1 & 85.0 & 50.5 & 31.6 \\
			Florence-2-large-ft~\cite{xiao2024florence2} & 2023-11 & 30.1 & 36.9 & 53.2 & 31.1 & 22.6 & 37.5 & 35.5 & 56.1 & 40.7 & 14.9 & 32.5 & 33.2 & 56.7 & 32.4 & 14.8 \\
\bottomrule
		\end{tabularx}
	\end{table*}

	\begin{figure*}[t]
		\centering
		\includegraphics[width=\linewidth]{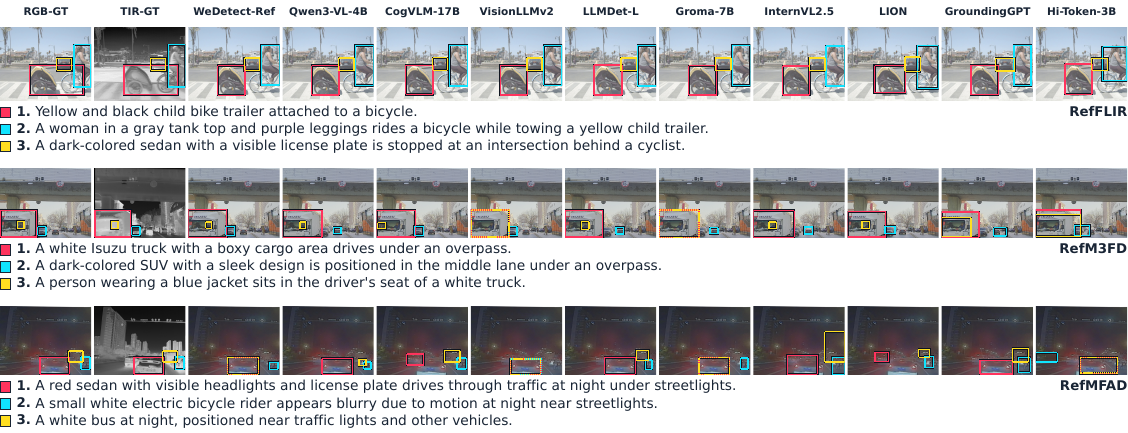}
		\captionof{figure}{Qualitative RGB-only grounding predictions from ten representative models on RefFLIR, RefM3FD, and RefMFAD.}
		\label{fig:fig3}
	\end{figure*}

	\subsection{Quantitative Comparison}
	\label{sec:quantitative-comparison}
	\indent \indent Owing to space constraints, Tables~\ref{tab:grounding-rgb-50}--\ref{tab:grounding-rgbt-70} include 60 of the 76 evaluated methods; results for the other 16 are available in the \href{https://github.com/lyf0801/RGBT-ZeroShot-Bench#readme}{project README}. The six tables report Acc@0.5 and Acc@0.7 for RGB, thermal, and paired RGB-T inputs on the validation and test splits of RefFLIR, RefM3FD, and RefMFAD. Each test result is further broken down into TestA, TestB, and TestC according to the dataset split.

	Table~\ref{tab:grounding-rgb-50} reports RGB-only Acc@0.5 for the 60 methods.
	On the RefFLIR and RefMFAD test splits, WeDetect-Ref-4B ranks first, with 79.1\% and 72.0\%, respectively.
	Qwen3-VL-8B ranks first on the full RefM3FD test split at 79.5\%, while OP-HRG-Qwen3VL-4B has the highest RefM3FD validation-split score at 79.8\%.
	For a finer-grained test analysis, RGBT-GroundBench~\cite{zhao2026rgbtgroundbench} reports TestA, TestB, and TestC according to illumination and target size.
	TestA covers normal-sized targets under normal or strong illumination, TestB covers nighttime scenes under weak or very weak illumination, and TestC covers small targets.
	TestB and TestC can overlap when a small target appears in a low-light nighttime scene.
	On the RefFLIR test subsets, Qwen3-VL-8B obtains RGB-only Acc@0.5 of 94.7\% on TestA, 69.4\% on TestB, and 61.4\% on TestC.
	On the RefMFAD test sets, WeDetect-Ref-4B obtains Acc@0.5 of 89.5\% on TestA, 69.0\% on TestB, and 60.3\% on TestC.

	As shown in Table~\ref{tab:grounding-thermal-50}, the relative performance of RGB and thermal inputs varies across datasets. WeDetect-Ref-4B ranks first on the full test split of each dataset, scoring 78.5\% on RefFLIR, 67.8\% on RefM3FD, and 55.4\% on RefMFAD.
	Compared with its RGB-only scores on those same full test splits, the thermal-only result is lower on RefM3FD (67.8\% versus 78.7\%) and RefMFAD (55.4\% versus 72.0\%), while the RefFLIR scores are close (78.5\% versus 79.1\%).
	Within the RefFLIR test subsets, the modality comparison varies by~\mbox{subset.}
	On~TestA,~\mbox{WeDetect-Ref-4B} scores 90.8\% with thermal-only input and 95.3\% with RGB-only input.
	On TestB and TestC, the thermal-only scores are higher, at 72.7\% versus 70.0\% and 66.0\% versus 62.1\%, respectively.
	The~same~method also scores higher with thermal-only input on the RefFLIR validation split, at 75.0\% versus 71.1\% with RGB-only input.
	
	\begin{figure*}[t]
		\centering
		\includegraphics[width=\linewidth]{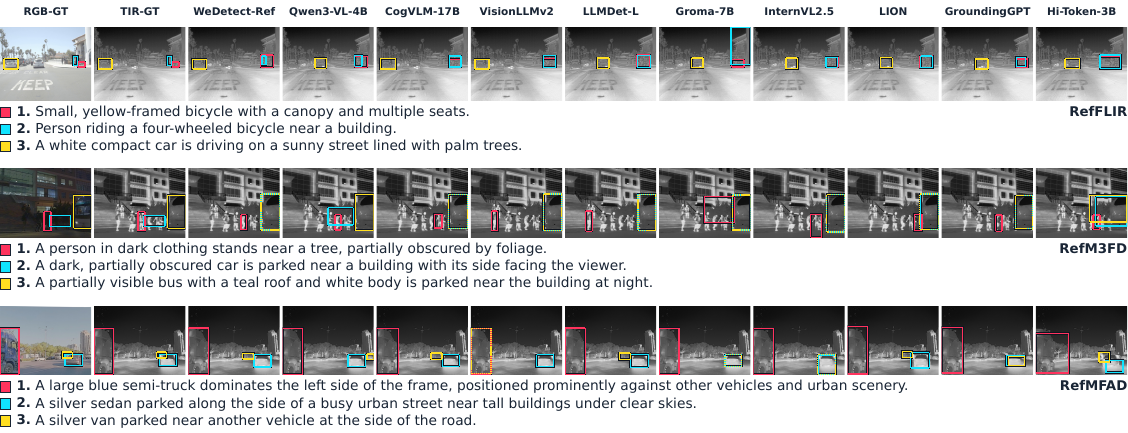}
		\captionof{figure}{Qualitative thermal-only grounding predictions from ten representative models on RefFLIR, RefM3FD, and RefMFAD.}
		\label{fig:fig4}
	\end{figure*}
	
	\begin{figure*}[t]
		\centering
		\includegraphics[width=\linewidth]{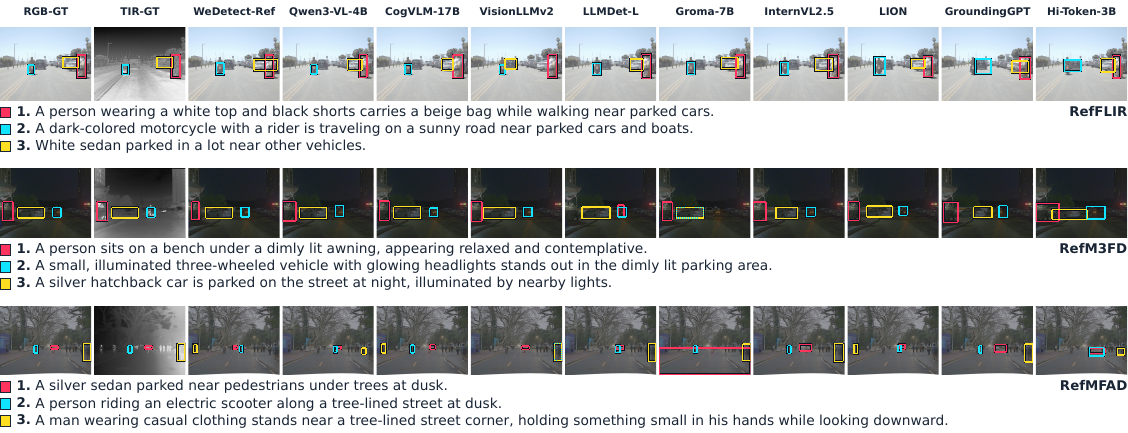}
		\captionof{figure}{Qualitative paired RGB-T grounding predictions from ten representative models on RefFLIR, RefM3FD, and RefMFAD.}
		\label{fig:fig5}
	\end{figure*}
	
	Paired RGB-T inputs improve several methods, although the gains depend on the model and dataset as revealed in Table~\ref{tab:grounding-rgbt-50}. 
	On the full test splits, paired RGB-T input exceeds both RGB-only and thermal-only Acc@0.5 for 42 of the 60 methods on RefFLIR, 23 on RefM3FD, and 8 on RefMFAD.
	The best paired-input result on the full RefFLIR test split is 83.1\% from ObjEmbed-4B, compared with 78.5\% for the same method with RGB-only input.
	Among the RefFLIR test subsets, its largest gain over RGB-only input occurs on TestC, where Acc@0.5 increases from 61.8\% to 71.5\% with paired RGB-T input. 
	On the full RefM3FD test split, Qwen3.8-27B ranks first with paired RGB-T input at 81.4\%, 2.2 percentage points above its RGB-only score of 79.2\%.
	On the full RefMFAD test split, WeVisOne-VL-4B ranks first with paired RGB-T input at 70.5\%; its RGB-only score on that same split is higher at 71.2\%.
	
	Table~\ref{tab:grounding-rgb-70} reports RGB results at Acc@0.7 across the three visual grounding datasets. The leading method differs by dataset: Moondream3.1-9B-A2B leads RefFLIR test at 60.2\%, VLX-Seek-1.5-10B leads RefM3FD at 72.0\%, and WeVisOne-VL-4B leads RefMFAD at 65.9\%. On the RefM3FD dataset, VLX-Seek-1.5-10B decreases from 79.1\% at Acc@0.5 to 72.0\% at Acc@0.7, while Qwen3-VL-8B decreases from 79.5\% to 69.1\%. Their ranking therefore reverses when tighter box overlap is required. WeVisOne-VL-4B retains a comparatively high RefMFAD test score, decreasing from 71.2\% to 65.9\%. Precise localization remains challenging on individual subsets. On RefFLIR, Moondream3.1-9B-A2B scores 86.0\% on TestA, 48.0\% on TestB, and 33.3\% on TestC at Acc@0.7.

	Table~\ref{tab:grounding-thermal-70} reports thermal results at Acc@0.7 across the three datasets. WeDetect-Ref-4B leads RefFLIR and RefM3FD test at 68.4\% and 61.3\%, respectively. Griffon-G-27B records the highest RefMFAD test score at 43.4\%, closely followed by WeDetect-Ref-4B at 43.3\%. The relative modality advantage of RGB and thermal input depends on the dataset. For WeDetect-Ref-4B, thermal input is higher on RefFLIR, at 68.4\% versus 59.8\% with RGB, whereas RGB is higher on RefM3FD, at 71.1\% versus 61.3\%, and on RefMFAD, at 64.7\% versus 43.3\%. RefMFAD TestC remains difficult across all methods, with a maximum of 27.3\% from Qwen3.8-27B. For Moondream3.1-9B-A2B, the RefMFAD TestA score reaches 73.8\%, while TestB and TestC scores are 37.2\% and 20.2\%.
	
	Table~\ref{tab:grounding-rgbt-70} reports RGB-T results in terms of Acc@0.7 across all three datasets. ObjEmbed-4B leads on the RefFLIR test set at 70.2\%, while WeVisOne-VL-4B leads RefM3FD and RefMFAD at 73.9\% and 63.3\%, respectively. 
	However, RGB-T fusion is not uniformly better than a single modality. 
	Compared with RGB-only input, RGB-T fusion improves test accuracy by 10.6 percentage points for ObjEmbed-4B on RefFLIR and 2.4 points for WeVisOne-VL-4B on RefM3FD, but reduces the latter's accuracy by 2.6 points on RefMFAD. 
	The RefM3FD leader also changes from Qwen3.8-27B at Acc@0.5 to WeVisOne-VL-4B at Acc@0.7. 
	Substantial performance gaps across test subsets persist even with RGB-T fusion. 
	ObjEmbed-4B scores 88.2\%, 65.6\%, and 49.9\% on RefFLIR TestA/B/C, while WeVisOne-VL-4B scores 84.9\%, 59.9\%, and 49.2\% on the corresponding RefMFAD subsets.
	
	Fig.~\ref{fig:fig2} complements the tables by showing Acc@0.7 across all 15 dataset splits for ten methods sampled at approximately even intervals in the ranking by mean validation Acc@0.5 over the 76 methods. The radar profiles show that performance varies across both input modality and dataset. For example, WeDetect-Ref-4B scores higher with thermal than RGB input on RefFLIR test (68.4\% versus 59.8\%), but lower with thermal input on RefMFAD (43.3\% versus 64.7\%). The plots also make the TestA-to-TestB/TestC drop visible across methods, with especially low TestC scores on both RefM3FD and RefMFAD.
	
	\begin{figure*}[t]
		\centering
		\includegraphics[width=\linewidth]{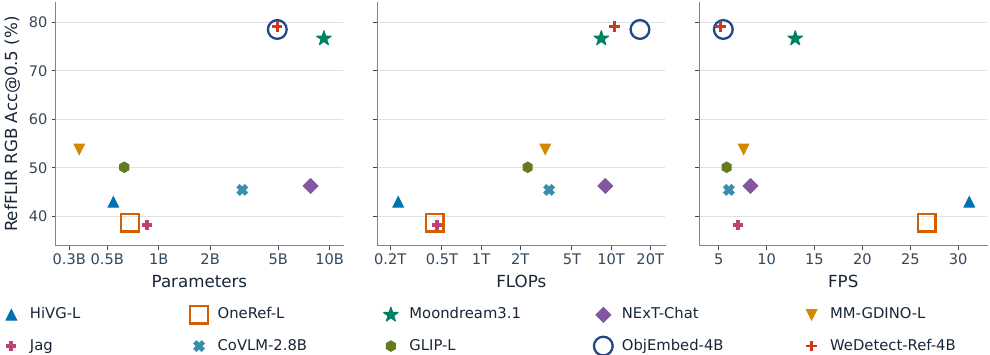}
		\captionof{figure}{Acc@0.5 of the RefFLIR test set with RGB input versus parameter count, FLOPs, and FPS for the ten fastest methods.}
		\label{fig:fig_eficiency}
		
	\end{figure*}
	
	\subsection{Qualitative Results}
	\label{sec:qualitative-results}
	\indent \indent Fig.~\ref{fig:fig3} compares the RGB-only predictions of ten models. Red, blue, and yellow outlines correspond to expressions 1, 2, and 3, respectively. When two predictions in a panel have pairwise IoU of at least 0.95, the later outline is dashed so both boxes remain visible without shifting either prediction. In the RefFLIR example, the models agree closely on the location of the cyclist and the sedan. For the child trailer, most predicted boxes align with the left edge of the annotation but stop well short of its right edge. In the RefM3FD example, the driver occupies a small region within the white truck. Groma-7B draws the same box around the entire truck for both expressions, whereas WeDetect-Ref-4B places a separate, smaller box around the driver inside the cab. In the RefMFAD night scene, VisionLLMv2 places nearly identical boxes around the red sedan for all three expressions, including those referring to the bicycle rider and the bus.
	
	With thermal input, localization quality varies even among objects in the same scene, as shown in Fig.~\ref{fig:fig4}. In the RefFLIR example, the boxes for the bicycle with a canopy extend beyond its annotated boundary to include part of the rider. All ten boxes overlap the bicycle annotation, yet each falls below the IoU threshold of 0.5. In the RefM3FD example, several models place the box for the partially obscured car over the bus at the right edge of the image. In the RefMFAD example, models consistently locate the large truck on the left, but their silver-van boxes vary. For instance, Hi-Token-3B's box matches the annotation's top but is too tall.
	
	Fig.~\ref{fig:fig5} shows where ambiguity persists with paired RGB-T input. In the RefFLIR example, all ten models locate the pedestrian carrying a bag, but VisionLLMv2 places the box for the white sedan well to the left of its annotated position. In the RefM3FD example, Groma-7B places the same box around the hatchback for both vehicle descriptions. CogVLM-17B draws separate boxes around the hatchback and the smaller three-wheeled vehicle to its right. In the RefMFAD example, one expression refers to a person riding an electric scooter and another to a man standing at a street corner. VisionLLMv2 places a red box on the sedan and nearly coincident blue and yellow boxes for the other two expressions, both around the standing man. The dashed yellow outline reveals the third prediction over the blue one. Groma-7B and InternVL2.5-8B instead distinguish them.

	\subsection{Efficiency Analysis}
	\label{sec:efficiency-analysis}
	\indent \indent Table~\ref{tab:efficiency-rgb-flir} reports RGB inference efficiency for 60 methods on the RefFLIR test set at batch size 1. The two dedicated visual grounding models, HiVG-L and OneRef-L, lead in throughput at 31.16 and 26.72 FPS, but both remain below 43\% Acc@0.5. Moondream3.1 is the fastest evaluated MLLM at 12.99 FPS and reaches 76.62\% Acc@0.5. WeDetect-Ref-4B achieves the highest Acc@0.5 among all 76 evaluated methods, at 79.09\% and 5.18 FPS. With 4.94B parameters, it is about one-fifth the size of Qwen3.8-27B, yet scores 0.48 percentage points higher and runs over twenty times faster. The highest-accuracy general-purpose MLLMs are nearly tied: Qwen3.8-27B reaches 78.61\%, compared with 78.56\% for Qwen3-VL-8B. Qwen3-VL-8B delivers 2.7 times the throughput, 0.62 versus 0.23 FPS, and uses less peak memory, 17.75 versus 52.45~GiB. Other efficiency measures reveal distinct bottlenecks. OP-HRG-Qwen3VL-4B has the lowest throughput at 0.12 FPS and a median latency of 8.13~s, compared with 0.60~s for IoU-PD despite their matching parameter counts. Artemis-3B has the highest P95 latency at 12.27~s. EGM-8B, with roughly one-third of Qwen3.8-27B's parameters, reaches the highest peak memory at 70.19~GiB, 17.74~GiB above Qwen3.8-27B. These comparisons show that model scale and accuracy alone do not capture the operational cost of inference.
	
	Fig.~\ref{fig:fig_eficiency} compares Acc@0.5 with parameter count, FLOPs, and throughput for the ten fastest methods. In the accuracy--throughput plot, the Pareto frontier comprises HiVG-L at 42.97\% and 31.16 FPS, Moondream3.1 at 76.62\% and 12.99 FPS, ObjEmbed-4B at 78.47\% and 5.48 FPS, and WeDetect-Ref-4B at 79.09\% and 5.18 FPS. Each point is non-dominated, meaning no other plotted method is both more accurate and faster. The remaining six plotted methods are dominated by at least one of these four. Their latency distributions also differ: Moondream3.1 and OneRef-L have similar P50 values, 38.02 and 37.23~ms, but Moondream3.1's P95 is more than three times higher, 123.10 versus 39.90~ms. ObjEmbed-4B and WeDetect-Ref-4B have the same 4.94B parameters and nearly identical peak memory, 11.31 and 11.25~GiB. ObjEmbed is 0.30 FPS faster, whereas WeDetect is 0.62 percentage points more accurate and has a lower P95, 250.65 versus 341.73~ms. ObjEmbed is faster despite higher profiled FLOPs, 16.67 versus 10.60 TFLOPs. WeDetect also exceeds Qwen3.8-27B in accuracy with less than half its profiled FLOPs. Accuracy, throughput, and tail latency favor different models.
	
	\clearpage
	
	\begin{table*}[p]
		\centering
		\caption{Inference efficiency on the RefFLIR test set (batch size=1 with RGB input). P50 and P95 denote the median and 95th percentile of latency over 2,104 test samples. FLOPs are profiler-supported MAC-derived counts for the first test sample (two per MAC).}
		\label{tab:efficiency-rgb-flir}
		\small
		\renewcommand{\arraystretch}{0.894}
		\setlength{\tabcolsep}{2pt}
		\setlength{\aboverulesep}{1pt}
		\setlength{\belowrulesep}{1pt}
		\begin{tabular*}{\textwidth}{@{\extracolsep{\fill}}lrrrrrr@{\extracolsep{0pt}\hspace{9pt}}c@{}}
			\toprule
			\textbf{Method} & Params (B) & FLOPs (T) & Peak (GiB) & P50 (ms) & P95 (ms) & FPS & Acc@0.5 \\
			\midrule
			GLIP-L~\cite{li2022glip} & 0.63 & 2.28 & 5.59 & 170.60 & 174.16 & 5.84 & 50.10 \\
			Kosmos-2~\cite{peng2024kosmos2} & 1.66 & 0.42 & 7.88 & 77.32 & 526.20 & 4.89 & 50.57 \\
			Shikra-7B~\cite{chen2023shikra} & 6.74 & 4.97 & 15.01 & 627.89 & 694.60 & 1.57 & 55.51 \\
			Ferret-13B~\cite{you2024ferret} & 13.37 & 19.94 & 27.95 & 1269.28 & 1483.30 & 0.79 & 57.56 \\
			MiniGPT-v2~\cite{chen2023minigptv2} & 7.78 & 6.47 & 16.53 & 525.03 & 549.11 & 1.91 & 52.80 \\
			PINK~\cite{xuan2024pink} & 7.05 & 4.62 & 15.53 & 725.69 & 814.11 & 1.34 & 52.23 \\
			CogVLM-17B~\cite{wang2024cogvlm} & 17.64 & 27.77 & 37.04 & 1157.32 & 1176.92 & 0.87 & 72.86 \\
			Florence-2-large-ft~\cite{xiao2024florence2} & 0.77 & 1.80 & \textbf{3.21} & 238.12 & 425.28 & 3.96 & 47.01 \\
			NExT-Chat-7B-336~\cite{zhang2024nextchat} & 7.74 & 9.03 & 16.59 & 120.46 & 127.11 & 8.31 & 46.25 \\
			APE-L\_D~\cite{shen2024ape} & 1.07 & 6.31 & 23.19 & 298.84 & 315.03 & 3.30 & 47.34 \\
			\mbox{LLaVA-Grounding-v0-7B~\cite{zhang2024llavagrounding}} & 7.15 & 5.62 & 17.22 & 2242.50 & 3458.19 & 0.44 & 40.49 \\
			GroundingGPT~\cite{li2024groundinggpt} & 9.40 & 9.52 & 19.97 & 666.25 & 699.19 & 1.52 & 55.42 \\
			MM-GroundingDINO-L~\cite{zhao2024mmgroundingdino} & \textbf{0.34} & 3.11 & 5.15 & 131.61 & 133.24 & 7.60 & 53.80  \\
			VisCoT-13B~\cite{shao2024viscot} & 13.35 & 18.29 & 27.87 & 998.53 & 1031.47 & 1.01 & 70.67 \\
			Groma-7B~\cite{ma2024groma} & 7.38 & 10.98 & 31.52 & 235.54 & 244.72 & 4.30 & 65.40 \\
			HiVG-L~\cite{xiao2024hivg} & 0.54 & \textbf{0.23} & 3.78 & \textbf{31.53} & \textbf{34.70} & \textbf{31.16} & 42.97  \\
			VisionLLMv2~\cite{wu2024visionllmv2} & 7.13 & 42.80 & 20.40 & 358.08 & 363.33 & 2.79 & 72.67  \\
			Qwen2-VL-7B~\cite{wang2024qwen2vl} & 8.29 & 9.28 & 17.09 & 789.10 & 851.88 & 1.28 & 68.92 \\
			Griffon-G-27B~\cite{zhan2026griffong} & 27.93 & 84.38 & 67.27 & 3198.92 & 7847.04 & 0.23 & 74.24 \\
			OneRef-L~\cite{xiao2024oneref} & 0.68 & 0.44 & 3.82 & 37.23 & 39.90 & 26.72 & 38.69 \\
			ChatRex-7B~\cite{jiang2026chatrex} & 7.51 & 13.27 & 19.45 & 559.94 & 719.31 & 1.78 & 72.10 \\
			DeepSeek-VL2~\cite{wu2024deepseekvl2} & 27.48 & 14.37 & 53.45 & 2149.54 & 2528.64 & 0.47 & 67.54 \\
			LLMDet-L~\cite{fu2025llmdet} & \textbf{0.34} & 3.11 & 8.95 & 277.97 & 283.92 & 3.59 & 60.84 \\
			Migician-7B~\cite{li2025migician} & 8.29 & 9.32 & 19.45 & 578.59 & 596.52 & 1.74 & 71.82 \\
			Qwen2.5-VL-7B~\cite{bai2025qwen25vl} & 8.29 & 9.08 & 16.82 & 1179.21 & 1325.29 & 0.86 & 76.09 \\
			RexSeek-3B~\cite{jiang2025rexseek} & 3.78 & 5.81 & 10.38 & 775.26 & 957.66 & 1.31 & 72.39  \\
			Vision-R1-7B~\cite{zhan2026visionr1} & 8.29 & 9.05 & 16.84 & 1388.72 & 1575.71 & 0.70 & 76.47 \\
			PR1-Grounding-2B~\cite{yu2025perceptionr1} & 2.21 & 3.44 & 57.25 & 223.93 & 271.37 & 4.46 & 73.19 \\
			VLM-R1-REC-3B~\cite{shen2025vlmr1} & 3.75 & 5.41 & 8.50 & 2750.31 & 3335.17 & 0.36 & 74.48 \\
			DeepEyes-7B~\cite{zheng2026deepeyes} & 8.29 & 9.59 & 17.23 & 1339.90 & 1515.16 & 0.75 & 71.44 \\
			UniVG-R1~\cite{bai2025univgr1} & 8.29 & 10.07 & 17.68 & 2357.09 & 3555.08 & 0.40 & 75.05 \\
			VisionReasoner-7B~\cite{liu2026visionreasoner} & 8.29 & 20.38 & 17.04 & 3191.80 & 5351.32 & 0.28 & 74.71 \\
			TreeVGR-7B~\cite{wang2026treevgr} & 8.29 & 27.53 & 17.16 & 3327.15 & 4834.63 & 0.27 & 70.96 \\
			InternVL3.5-8B~\cite{wang2025internvl35} & 8.53 & 64.58 & 30.84 & 2269.24 & 2525.08 & 0.44 & 71.06 \\
			Ovis2.5-9B~\cite{lu2025ovis25} & 9.17 & 7.55 & 18.87 & 1746.00 & 2091.93 & 0.54 & 71.34 \\
			Keye-VL-1.5-8B~\cite{yang2025keyevl15} & 8.70 & 8.93 & 18.17 & 901.31 & 944.01 & 1.12 & 56.75 \\
			MiniCPM-V-4.5~\cite{yu2026minicpmv45} & 8.70 & 7.24 & 19.39 & 1112.96 & 1349.87 & 0.90 & 65.64  \\
			Rex-Omni~\cite{jiang2026rexomni} & 3.75 & 4.91 & 9.01 & 771.34 & 1198.84 & 1.23 & 74.90 \\
			Qwen3-VL-8B~\cite{bai2025qwen3vl} & 8.77 & 7.10 & 17.75 & 1599.23 & 1853.46 & 0.62 & 78.56 \\
			Artemis-3B~\cite{tang2026artemis} & 3.75 & 6.61 & 8.54 & 3626.32 & 12266.38 & 0.20 & 75.81 \\
			GLM-4.6V-Flash-9B~\cite{zai2025glm46vflash} & 10.29 & 10.74 & 20.73 & 1283.82 & 1504.27 & 0.78 & 75.90 \\
			WeDetect-Ref-4B~\cite{fu2026wedetect} & 4.94 & 10.60 & 11.25 & 153.15 & 250.65 & 5.18 & \textbf{79.09} \\
			EGM-8B~\cite{zhan2026egm} & 8.77 & 8.04 & 70.19 & 1386.28 & 1552.49 & 0.72 & 59.51 \\
			Youtu-VL-4B-Instruct~\cite{wei2026youtuvl} & 5.34 & 11.23 & 12.52 & 518.30 & 543.52 & 1.92 & 60.69 \\
			ObjEmbed-4B~\cite{fu2026objembed} & 4.94 & 16.67 & 11.31 & 41.22 & 341.73 & 5.48 & 78.47 \\
			Qwen3.5-9B~\cite{qwenteam2026qwen35} & 9.41 & 7.23 & 18.88 & 2319.12 & 2600.05 & 0.43 & 77.28 \\
			LocateAnything~\cite{wang2026locateanything} & 3.52 & 5.25 & 10.44 & 244.38 & 352.02 & 3.95 & 76.52 \\
			LLaVA-OneVision-2-8B~\cite{an2026llavaonevision2} & 8.53 & 8.36 & 17.34 & 823.18 & 881.80 & 1.22 & 61.36 \\
			Gemma4-E4B-it~\cite{gemmateam2026gemma4} & 7.94 & 3.59 & 16.31 & 3050.35 & 3518.76 & 0.32 & 64.59 \\
			IoU-PD~\cite{zhu2026ioupd} & 4.44 & 3.62 & 10.44 & 600.72 & 643.76 & 1.67 & 72.15 \\
			Moondream3.1-9B-A2B~\cite{moondream2026moondream31} & 9.26 & 8.41 & 22.36 & 38.02 & 123.10 & 12.99 & 76.62 \\
			OP-HRG-Qwen3VL-4B~\cite{mehrab2026ophrg} & 4.44 & 19.72 & 10.19 & 8134.62 & 9371.78 & 0.12 & 77.57 \\
			VLX-Seek-1.5-10B~\cite{omailab2026vlxseek15} & 10.12 & 10.75 & 21.23 & 2024.59 & 2339.14 & 0.49 & 77.00 \\
			Hi-Token-3B~\cite{zhu2026hitoken} & 3.75 & 4.81 & 25.50 & 571.01 & 618.64 & 1.74 & 50.76 \\
			Qwen3.8-27B~\cite{qwenteam2026qwen38} & 27.36 & 22.33 & 52.45 & 4312.75 & 4816.43 & 0.23 & 78.61 \\
			GroundAnything~\cite{yu2026groundanything} & 4.84 & 9.96 & 17.34 & 457.63 & 560.66 & 2.18 & 65.35 \\
			GroundingPI-4B~\cite{yu2026groundingpi} & 4.84 & 5.67 & 27.69 & 752.60 & 925.39 & 1.34 & 74.62 \\
			Jag~\cite{zhu2026jag} & 0.85 & 0.46 & 5.82 & 142.19 & 147.29 & 7.00 & 38.26 \\
			LOCUS-2B~\cite{talha2026locus} & 2.13 & 2.62 & 5.39 & 183.96 & 289.99 & 5.07 & 74.14 \\
			WeVisOne-VL-4B~\cite{liang2026wevisonevl} & 4.84 & 3.74 & 10.44 & 685.91 & 858.27 & 1.47 & 77.33 \\
			\bottomrule
		\end{tabular*}
	\end{table*}

	\begin{table*}[p]
		\centering
		\caption{Scene-level Acc@0.5 (\%) on the RefFLIR test set using RGB-T inputs. The 13 scene types are Urban~(UB), Suburban~(SU), Rural~(RR), Highway~(HW), Residential~(RS), Industrial~(ID), Parking~(PL),  Intersection~(IT), Tunnel~(TN), Bridge~(BG),  Campus~(CP), Market~(MK), and Waterfront~(WF). A slash (/) indicates an empty subset.}
		\label{tab:fine-scene-flir}
		\RGBTResultFormat
		\renewcommand{\arraystretch}{0.85}
		\setlength{\belowrulesep}{1.5pt}
\begin{tabularx}{\textwidth}{@{}>{\raggedright\arraybackslash}p{1.65in}@{\hspace{1pt}}c@{\hspace{4pt}}*{13}{>{\centering\arraybackslash}X}@{}}
			\toprule
			\multirow{2}{*}{\textbf{Method}} & \multirow{2}{*}{\textbf{Release}} & \multicolumn{13}{c}{\textbf{RefFLIR (Scene Types)}} \\
			\cmidrule(lr){3-15}
			& & UB & SU & RR & HW & RS & ID & PL & IT & TN & BG & CP & MK & WF \\
			\textit{Expressions} & & 320 & 242 & 0 & 1 & 77 & 0 & 180 & 712 & 10 & 68 & 0 & 152 & 342 \\
			\midrule
			GLIP-L~\cite{li2022glip} & 2022-06 & 40.3 & 53.7 & / & \textbf{100.0} & 54.5 & / & 58.3 & 46.2 & 80.0 & 42.6 & / & 46.7 & 54.7 \\
			Kosmos-2~\cite{peng2024kosmos2} & 2023-06 & 50.3 & 48.8 & / & \textbf{100.0} & 57.1 & / & 53.9 & 50.0 & 70.0 & 26.5 & / & 41.4 & 56.7 \\
			Shikra-7B~\cite{chen2023shikra} & 2023-06 & 50.9 & 56.6 & / & \textbf{100.0} & 70.1 & / & 67.2 & 51.0 & 60.0 & 44.1 & / & 51.3 & 60.2 \\
			Ferret-13B~\cite{you2024ferret} & 2023-10 & 53.8 & 59.1 & / & \textbf{100.0} & 63.6 & / & 68.3 & 53.7 & 80.0 & 39.7 & / & 49.3 & 64.9 \\
			MiniGPT-v2~\cite{chen2023minigptv2} & 2023-10 & 47.2 & 50.4 & / & \textbf{100.0} & 57.1 & / & 55.0 & 46.1 & 50.0 & 30.9 & / & 42.8 & 54.1 \\
\bottomrule
		\end{tabularx}
	\end{table*}
	
	\begin{table*}[p]
		\centering
		\caption{Scene-level Acc@0.5 (\%) on the RefM3FD test set using RGB-T inputs. The 13 scene types are Urban~(UB), Suburban~(SU), Rural~(RR), Highway~(HW), Residential~(RS), Industrial~(ID), Parking~(PL),  Intersection~(IT), Tunnel~(TN), Bridge~(BG),  Campus~(CP), Market~(MK), and Waterfront~(WF).}
		\label{tab:fine-scene-m3fd}
		\RGBTResultFormat
		\renewcommand{\arraystretch}{0.85}
		\setlength{\belowrulesep}{1.5pt}
		\begin{tabularx}{\textwidth}{@{}>{\raggedright\arraybackslash}p{1.65in}@{\hspace{1pt}}c@{\hspace{4pt}}*{13}{>{\centering\arraybackslash}X}@{}}
			\toprule
			\multirow{2}{*}{\textbf{Method}} & \multirow{2}{*}{\textbf{Release}} & \multicolumn{13}{c}{\textbf{RefM3FD (Scene Types)}} \\
			\cmidrule(lr){3-15}
			& & UB & SU & RR & HW & RS & ID & PL & IT & TN & BG & CP & MK & WF \\
			\textit{Expressions} & & 1819 & 334 & 173 & 84 & 147 & 9 & 166 & 244 & 87 & 96 & 345 & 127 & 145 \\
			\midrule
			GLIP-L~\cite{li2022glip} & 2022-06 & 49.6 & 37.7 & 12.1 & 50.0 & 42.2 & 66.7 & 60.8 & 50.8 & 41.4 & 45.8 & 49.9 & 48.8 & 20.7 \\
			Kosmos-2~\cite{peng2024kosmos2} & 2023-06 & 43.5 & 31.4 & 57.8 & 63.1 & 63.3 & 66.7 & 54.8 & 52.0 & 39.1 & 27.1 & 49.6 & 44.1 & 24.8 \\
			Shikra-7B~\cite{chen2023shikra} & 2023-06 & 54.3 & 31.1 & 50.9 & 53.6 & 69.4 & 66.7 & 69.3 & 59.4 & 39.1 & 33.3 & 51.0 & 56.7 & 30.3 \\
			Ferret-13B~\cite{you2024ferret} & 2023-10 & 54.2 & 31.7 & 56.1 & 63.1 & 67.3 & 66.7 & 69.3 & 59.0 & 43.7 & 35.4 & 55.1 & 55.9 & 31.7 \\
			MiniGPT-v2~\cite{chen2023minigptv2} & 2023-10 & 47.4 & 29.0 & 60.1 & 60.7 & 60.5 & 66.7 & 56.0 & 56.1 & 39.1 & 26.0 & 48.1 & 37.8 & 26.2 \\
\bottomrule
		\end{tabularx}
	\end{table*}
	
	\begin{table*}[p]
		\centering
		\caption{Scene-level Acc@0.5 (\%) on the RefMFAD test set using RGB-T inputs. The 13 scene types are Urban~(UB), Suburban~(SU), Rural~(RR), Highway~(HW), Residential~(RS), Industrial~(ID), Parking~(PL),  Intersection~(IT), Tunnel~(TN), Bridge~(BG),  Campus~(CP), Market~(MK), and Waterfront~(WF).}
		\label{tab:fine-scene-mfad}
		\RGBTResultFormat
		\renewcommand{\arraystretch}{0.85}
		\setlength{\belowrulesep}{1.5pt}
		\begin{tabularx}{\textwidth}{@{}>{\raggedright\arraybackslash}p{1.65in}@{\hspace{1pt}}c@{\hspace{4pt}}*{13}{>{\centering\arraybackslash}X}@{}}
			\toprule
			\multirow{2}{*}{\textbf{Method}} & \multirow{2}{*}{\textbf{Release}} & \multicolumn{13}{c}{\textbf{RefMFAD (Scene Types)}} \\
			\cmidrule(lr){3-15}
			& & UB & SU & RR & HW & RS & ID & PL & IT & TN & BG & CP & MK & WF \\
			\textit{Expressions} & & 1649 & 430 & 52 & 593 & 122 & 18 & 92 & 673 & 194 & 202 & 209 & 5 & 5 \\
			\midrule
			GLIP-L~\cite{li2022glip} & 2022-06 & 39.8 & 44.7 & 40.4 & 39.0 & 44.3 & 44.4 & 52.2 & 42.9 & 55.7 & 38.6 & 41.1 & 60.0 & 40.0 \\
			Kosmos-2~\cite{peng2024kosmos2} & 2023-06 & 35.3 & 35.3 & 38.5 & 38.4 & 43.4 & 16.7 & 51.1 & 33.4 & 45.4 & 41.1 & 36.4 & 40.0 & 60.0 \\
			Shikra-7B~\cite{chen2023shikra} & 2023-06 & 43.5 & 40.0 & 44.2 & 44.0 & 41.8 & 33.3 & 54.3 & 38.6 & 46.4 & 48.5 & 39.2 & 40.0 & 60.0 \\
			Ferret-13B~\cite{you2024ferret} & 2023-10 & 45.5 & 40.0 & 32.7 & 47.9 & 44.3 & 44.4 & 60.9 & 40.3 & 42.3 & 49.0 & 43.5 & 60.0 & 60.0 \\
			MiniGPT-v2~\cite{chen2023minigptv2} & 2023-10 & 38.3 & 34.2 & 32.7 & 39.0 & 40.2 & 33.3 & 48.9 & 34.6 & 49.5 & 44.6 & 36.8 & 40.0 & \textbf{80.0} \\
\bottomrule
		\end{tabularx}
	\end{table*}
	
	\begin{table*}[p]
		\caption{Acc@0.5 (\%) on the RefFLIR, RefM3FD, and RefMFAD test sets using RGB-T inputs. The four weather conditions are Foggy~(FY), Rainy~(RY), Sunny~(SY), and Cloudy~(CY).}
		\label{tab:fine-weather}
		\RGBTResultFormat
		\renewcommand{\arraystretch}{0.86}
		\setlength{\belowrulesep}{1.5pt}
		\begin{tabularx}{\textwidth}{@{}>{\raggedright\arraybackslash}p{1.65in}@{\hspace{1pt}}c@{\hspace{4pt}}*{12}{>{\centering\arraybackslash}X}@{}}
			\toprule
			\multirow{2}{*}{\textbf{Method}} & \multirow{2}{*}{\textbf{Release}} & \multicolumn{4}{c}{\textbf{RefFLIR (Weather)}} & \multicolumn{4}{c}{\textbf{RefM3FD (Weather)}} & \multicolumn{4}{c}{\textbf{RefMFAD (Weather)}} \\
			\cmidrule(lr){3-6}\cmidrule(lr){7-10}\cmidrule(lr){11-14}
			& & FY & RY & SY & CY & FY & RY & SY & CY & FY & RY & SY & CY \\
			\textit{Expressions} & & 230 & 37 & 1471 & 366 & 285 & 638 & 1419 & 1434 & 874 & 322 & 302 & 2746 \\
			\midrule
			GLIP-L~\cite{li2022glip} & 2022-06 & 40.4 & 51.4 & 52.2 & 41.3 & 28.1 & 39.3 & 53.1 & 44.9 & 36.8 & 38.2 & 57.0 & 42.2 \\
			Kosmos-2~\cite{peng2024kosmos2} & 2023-06 & 42.2 & 62.2 & 51.5 & 49.7 & 52.3 & 49.8 & 40.0 & 45.7 & 36.2 & 32.6 & 49.7 & 36.1 \\
			Shikra-7B~\cite{chen2023shikra} & 2023-06 & 41.3 & 56.8 & 58.4 & 50.3 & 48.4 & 56.6 & 50.4 & 51.3 & 39.4 & 35.7 & 52.6 & 43.6 \\
			Ferret-13B~\cite{you2024ferret} & 2023-10 & 50.0 & 56.8 & 58.9 & 54.6 & 50.2 & 58.9 & 49.6 & 53.1 & 40.8 & 40.7 & 50.3 & 45.5 \\
			MiniGPT-v2~\cite{chen2023minigptv2} & 2023-10 & 40.9 & 56.8 & 50.6 & 44.3 & 54.0 & 52.5 & 41.6 & 46.7 & 34.1 & 32.3 & 51.7 & 39.0 \\
\bottomrule
		\end{tabularx}
	\end{table*}
	
	\begin{table*}[p]
		\centering
		\caption{Acc@0.5 (\%) on the RefFLIR, RefM3FD, and RefMFAD test sets using RGB-T inputs. The four illumination levels are Very Weak~(VL), Weak~(WL), Normal~(NL), and Strong~(SL).}
		\label{tab:fine-illumination}
		\RGBTResultFormat
		\renewcommand{\arraystretch}{0.86}
		\setlength{\belowrulesep}{1.5pt}
		\begin{tabularx}{\textwidth}{@{}>{\raggedright\arraybackslash}p{1.65in}@{\hspace{1pt}}c@{\hspace{4pt}}*{12}{>{\centering\arraybackslash}X}@{}}
			\toprule
			\multirow{2}{*}{\textbf{Method}} & \multirow{2}{*}{\textbf{Release}} & \multicolumn{4}{c}{\textbf{RefFLIR (Illumination)}} & \multicolumn{4}{c}{\textbf{RefM3FD (Illumination)}} & \multicolumn{4}{c}{\textbf{RefMFAD (Illumination)}} \\
			\cmidrule(lr){3-6}\cmidrule(lr){7-10}\cmidrule(lr){11-14}
			& & VL & WL & NL & SL & VL & WL & NL & SL & VL & WL & NL & SL \\
			\textit{Expressions} & & 8 & 624 & 6 & 1466 & 69 & 1025 & 2488 & 194 & 35 & 2411 & 1792 & 6 \\
			\midrule
			GLIP-L~\cite{li2022glip} & 2022-06 & 75.0 & 41.0 & 66.7 & 52.2 & 42.0 & 43.1 & 47.0 & 45.4 & 54.3 & 38.6 & 46.0 & 66.7 \\
			Kosmos-2~\cite{peng2024kosmos2} & 2023-06 & 50.0 & 47.6 & 66.7 & 51.4 & 55.1 & 52.5 & 41.8 & 37.6 & 40.0 & 35.3 & 38.8 & 16.7 \\
			Shikra-7B~\cite{chen2023shikra} & 2023-06 & 62.5 & 47.1 & 66.7 & 58.4 & 73.9 & 58.2 & 48.9 & 44.3 & 45.7 & 39.8 & 46.8 & 16.7 \\
			Ferret-13B~\cite{you2024ferret} & 2023-10 & 75.0 & 52.7 & 66.7 & 58.9 & 65.2 & 60.8 & 49.6 & 42.8 & 54.3 & 42.7 & 46.8 & 33.3 \\
			MiniGPT-v2~\cite{chen2023minigptv2} & 2023-10 & 50.0 & 43.8 & 33.3 & 50.6 & 69.6 & 55.4 & 43.0 & 33.5 & 45.7 & 35.2 & 42.4 & 66.7 \\
\bottomrule
		\end{tabularx}
	\end{table*}
	
	\begin{table*}[p]
		\centering
		\caption{Acc@0.5 (\%) on the RefFLIR, RefM3FD, and RefMFAD test sets using RGB-T inputs. The size groups are Normal Size~(NS) and Small Size~(SS). The occlusion levels are Partial Occlusion~(PO) and Heavy Occlusion~(HO).}
		\label{tab:fine-size-occlusion}
		\RGBTResultFormat
		\renewcommand{\arraystretch}{0.86}
		\setlength{\belowrulesep}{1.5pt}
		\begin{tabularx}{\textwidth}{@{}>{\raggedright\arraybackslash}p{1.65in}@{\hspace{1pt}}c@{\hspace{4pt}}*{12}{>{\centering\arraybackslash}X}@{}}
			\toprule
			\multirow{2}{*}{\textbf{Method}} & \multirow{2}{*}{\textbf{Release}} & \multicolumn{4}{c}{\textbf{RefFLIR (Size and Occ.)}} & \multicolumn{4}{c}{\textbf{RefM3FD (Size and Occ.)}} & \multicolumn{4}{c}{\textbf{RefMFAD (Size and Occ.)}} \\
			\cmidrule(lr){3-6}\cmidrule(lr){7-10}\cmidrule(lr){11-14}
			& & NS & SS & PO & HO & NS & SS & PO & HO & NS & SS & PO & HO \\
			\textit{Expressions} & & 1136 & 968 & 132 & 752 & 1928 & 1848 & 488 & 1564 & 1700 & 2544 & 282 & 1438 \\
			\midrule
			GLIP-L~\cite{li2022glip} & 2022-06 & 59.6 & 36.6 & 45.5 & 41.0 & 63.7 & 27.1 & 53.1 & 38.9 & 63.3 & 27.6 & 54.6 & 30.3 \\
			Kosmos-2~\cite{peng2024kosmos2} & 2023-06 & 75.0 & 21.4 & 70.5 & 37.8 & 68.5 & 19.9 & 63.1 & 32.1 & 66.7 & 16.8 & 55.7 & 24.5 \\
			Shikra-7B~\cite{chen2023shikra} & 2023-06 & 80.1 & 25.7 & 73.5 & 43.2 & 82.1 & 19.9 & 70.5 & 40.7 & 77.3 & 19.7 & 67.0 & 32.7 \\
			Ferret-13B~\cite{you2024ferret} & 2023-10 & 85.1 & 24.3 & 76.5 & 44.0 & 86.5 & 17.1 & 73.2 & 41.8 & 84.2 & 18.0 & 73.0 & 35.0 \\
			MiniGPT-v2~\cite{chen2023minigptv2} & 2023-10 & 75.3 & 17.1 & 66.7 & 35.5 & 76.5 & 14.9 & 66.0 & 37.1 & 74.2 & 14.5 & 66.0 & 28.0 \\
\bottomrule
		\end{tabularx}
	\end{table*}
	
	\clearpage

	\subsection{Fine-Grained Results}
	\label{sec:fine-grained-results}
	\indent \indent To examine how grounding accuracy varies across scene contexts, RGBT-GroundBench~\cite{zhao2026rgbtgroundbench} defines 13 scene types. Tables~\ref{tab:fine-scene-flir}--\ref{tab:fine-scene-mfad} report RGB-T Acc@0.5 for each scene on the three test sets. The scene rankings depend on the dataset rather than following a shared ordering. For Qwen3.8-27B, suburban scenes score above urban scenes on RefFLIR, 84.7\% versus 76.6\%, whereas urban scenes score above suburban scenes on RefM3FD, 81.5\% versus 73.7\%. The Expressions rows also show that category coverage varies substantially. RefFLIR has no rural or campus samples and only one highway sample, while RefMFAD has five samples each for market and waterfront. A 100.0\% highway score for RefFLIR indicates one correct prediction, while 80.0\% for market or waterfront for RefMFAD represents four of five. These percentages rest on very small subsets.
	
	To compare performance across weather conditions, RGBT-GroundBench groups test samples into foggy, rainy, sunny, and cloudy subsets. Table~\ref{tab:fine-weather} shows that the weather ranking changes across datasets, even for the same method. WeVisOne-VL-4B's sunny score exceeds its foggy score on RefFLIR, 81.6\% versus 72.2\%, and RefMFAD, 83.1\% versus 68.2\%. On RefM3FD, however, its foggy score is 86.0\%, above its sunny score of 80.8\%. The Expressions rows give important context for these comparisons: RefFLIR contains 37 rainy samples but 1,471 sunny samples, while RefMFAD contains 2,746 cloudy samples. The table therefore shows dataset-specific variation in weather performance, and small weather subsets make some percentages more sensitive to individual predictions.
	
	To examine performance under different lighting conditions, RGBT-GroundBench divides test samples into very weak, weak, normal, and strong illumination groups. Table~\ref{tab:fine-illumination} shows no common progression across illumination levels. Qwen3.8-27B declines from 87.0\% in very weak light to 75.3\% in strong light on RefM3FD, but rises from 62.9\% to 83.3\% across the same levels on RefMFAD. The counts explain why these percentages need to be read with their dataset context. RefM3FD contains 69 very-weak and 194 strong-light samples, whereas RefMFAD contains 35 and six, respectively. RefFLIR's normal-light group also has only six samples. The high or low percentages in these sparse groups are therefore susceptible to substantial changes from a few predictions.
	
	To assess the effects of target size and occlusion, RGBT-GroundBench reports separate Acc@0.5 values for normal-sized and small targets, and for partially and heavily occluded targets. Table~\ref{tab:fine-size-occlusion} shows lower accuracy for small than normal-sized targets across all listed methods and datasets. For WeDetect-Ref-4B, the normal-to-small gap is 26.5 percentage points on RefFLIR, 30.9 on RefM3FD, and 32.4 on RefMFAD. Heavy occlusion further reduces its accuracy relative to partial occlusion by 19.5, 21.3, and 28.5 percentage points, respectively. Heavy occlusion also usually lowers accuracy across the table, although the gap varies by method and dataset. On RefFLIR, ObjEmbed-4B leads on small targets at 71.5\%, whereas IoU-PD leads on normal-sized targets at 94.2\%. The Expressions rows show that partial-occlusion subsets are smaller than heavy-occlusion subsets in all three datasets, with 132 versus 752 samples on RefFLIR, 488 versus 1,564 on RefM3FD, and 282 versus 1,438 on RefMFAD. In summary, small targets degrade accuracy for all methods, while occlusion degrades performance unevenly across methods and datasets.

	\section{Conclusion}
	
	\indent \indent This report benchmarks 76 vision-language and grounding models on RefFLIR, RefM3FD, and RefMFAD. It compares RGB, thermal, and paired RGB-T inputs at Acc@0.5 and Acc@0.7, measures inference efficiency, and analyzes performance across fine-grained subsets. This study supports comparison with single-modality baselines and helps identify settings where zero-shot RGB-T grounding needs improvement. We draw four main empirical findings below.

	\textbf{1) General-purpose MLLMs can outperform grounding specialists.} With RGB-T input, Qwen3-VL-8B outperforms 29 of the 30 grounding- and perception-oriented MLLMs on all three test sets at Acc@0.5 and 28 at Acc@0.7. One specialist, WeVisOne-VL-4B, surpasses it at both thresholds on RefM3FD and RefMFAD.
	
	\textbf{2) The 4B models outperform much larger MLLMs.} Across the three test sets, WeDetect-Ref-4B achieves the highest mean Acc@0.5 with RGB alone at 76.6\% and thermal input alone at 67.2\%. For RGB-T, WeVisOne-VL-4B leads with a mean of 77.2\% across the three test sets, ahead of Qwen3.8-27B at 76.8\% and CogVLM-17B at 70.2\%.
	
	\textbf{3) Cross-modality fusion gains rarely extend to all three datasets.} Although integrating RGB and thermal cues improves accuracy over both single-modal baselines for most models on RefFLIR, such gains are less frequent on RefM3FD and RefMFAD. Only eight of the 76 evaluated models achieve consistent boosts on all three test sets.
	
	\textbf{4) Low-light conditions and small targets remain challenging.} Across all three datasets, the evaluated models achieve substantially higher mean RGB-T Acc@0.5 on TestA than on the low-light subset TestB and the small-target subset TestC. The largest performance drop occurs on TestC. Future RGB-T visual grounding benchmarks should place greater emphasis on low-light scenes and small targets across diverse environments.
	
	\section*{Acknowledgments}
	
	\indent \indent The authors thank Zhongguancun Academy for providing numerous NVIDIA A100 GPUs that enabled the large-scale zero-shot evaluations reported in this study.
	
	{
		\small
		\newcommand{\IEEENatLongAuthorList}[2]{#1}
		\bibliographystyle{ieeenat_fullname}
		\bibliography{main}
	}
	
	
\end{document}